\def\arxivpreprint{}
\documentclass{article}

\usepackage{iclr2027_conference,times}

\usepackage{amsmath,amsfonts,bm}

\def\eqref#1{equation~\ref{#1}}
\def\Eqref#1{Equation~\ref{#1}}

\def\1{\bm{1}}

\def\vs{{\bm{s}}}

\DeclareMathAlphabet{\mathsfit}{\encodingdefault}{\sfdefault}{m}{sl}
\SetMathAlphabet{\mathsfit}{bold}{\encodingdefault}{\sfdefault}{bx}{n}

\usepackage{amsmath}
\usepackage{amssymb}
\usepackage{amsthm}
\usepackage{booktabs}
\usepackage{array}
\usepackage{multirow}
\usepackage{graphicx}
\usepackage{placeins}
\usepackage{algorithm}
\usepackage{algpseudocode}
\usepackage{listings}
\usepackage{microtype}
\usepackage{hyperref}
\usepackage{url}

\usepackage[most]{tcolorbox}
\usepackage{xcolor}

\newtheorem{theorem}{Theorem}
\newtheorem{lemma}[theorem]{Lemma}
\newcommand{\DFT}{\textsc{DFT}}
\newcommand{\LCDFT}{\textsc{LC-DFT}}
\newcommand{\resultarrow}[1]{%
  \begingroup
  \setbox0=\hbox{X}%
  \raisebox{\dimexpr .5\ht0-.5\height+.5\depth\relax}{\(\scriptstyle #1\)}%
  \endgroup
}
\newcommand{\resulttask}[3]{%
  \shortstack[l]{{\bfseries #1~\resultarrow{#2}}\\[-1pt]{\scriptsize\itshape #3}}%
}
\newcommand{\resultsource}[2]{%
  \shortstack{#1\\[-1pt]{\scriptsize #2}}%
}
\lstdefinestyle{prompt}{
  basicstyle=\ttfamily\scriptsize,
  breaklines=true,
  columns=fullflexible,
  keepspaces=true,
  showstringspaces=false,
  frame=single
}

\title{Allocate, Don't Just Rank:\\
Reducing Redundancy in Test-Time Search\\
for Scientific Discovery}

\author{Chunli Peng, Chenghao Qiu, Yufeng Yang, Yining Yang, Yi Zhou, and Xiaoning Qian\\
\normalfont Texas A\&M University\quad
\texttt{\href{mailto:chunli.peng@tamu.edu}{chunli.peng@tamu.edu}, \href{mailto:xqian@tamu.edu}{xqian@tamu.edu}}}

\ifdefined\arxivpreprint
  \iclrfinalcopy
  \AddToHook{cmd/maketitle/after}{\lhead{Preprint.}}
\fi

\begin{document}

\maketitle

\begin{abstract}
Test-time search for scientific discovery reuses previously generated programs and mathematical constructions as context for further language-model generation.
Yet choosing solutions for their individual promise alone can waste parallel search attempts on variations of the same idea.
We formulate solution reuse as batch allocation: deciding which solutions should be explored together to advance the discovery frontier.
We introduce LC-DFT, a submodular optimization framework combining distributional frontier-tail quality (DFT) with lineage coverage (LC).
DFT scores the best outcomes of previous rollout bundles against historical rewards, providing a dense quality signal even when frontier improvements are rare.
LC uses shared search-tree ancestry to discount redundant contributions within the batch.
The search policy works whether the language model is frozen or updated between search steps.
With Qwen3-8B, LC-DFT improves mean scores over the PUCT baseline on mathematical construction, scheduling, and denoising problems.
Adding lineage coverage to DFT improves mean scores on six of nine problems.
Search-tree and semantic analyses show that LC-DFT selects less redundant solution batches in both lineage and semantics, producing offspring with lower semantic overlap.
With Qwen3.8-27B, LC-DFT advances the state of the art in Circle-32 packing and H200 TriMul, matching or beating 120B references on eight of ten problems at 50\% or 100\% of their rollout budgets.%
\ificlrfinal
  \begingroup
  \renewcommand{\thefootnote}{}
  \footnotetext[0]{Code: \url{https://github.com/test-time-search/discovery-frontier}}
  \endgroup
\fi
\end{abstract}

\section{Introduction}

Language-model-guided search has begun to produce new programs, algorithms, and mathematical constructions. FunSearch couples language-model proposals with executable evaluation \citep{romera2024funsearch}, and AlphaEvolve extends this pattern to broad program evolution \citep{novikov2025alphaevolve}. TTT-Discover additionally updates the language model on a single target problem while maintaining a buffer of previously generated solutions \citep{yuksekgonul2026learning}.

At test time, the search revisits solutions generated earlier for the same problem. Each selected solution, or \emph{parent}, provides the context for its own fixed-size rollout bundle. Choosing the parents thus allocates the next batch of attempts. Individual rankings ignore which parents are explored together, yet the batch's best outcome determines how far the frontier advances.

A parent can generate diverse offspring, but solutions with shared ancestry often inherit similar code, constructions, or reasoning structure. Reusing several such solutions together can concentrate attempts on similar outcomes, even when each has high individual quality.
FunSearch preserves diversity through separate program populations \citep{romera2024funsearch}, while SimpleTES excludes neighboring historical solutions from a shared prompt \citep{ye2026simpletes}. A solution's contribution to the next batch depends on which other solutions are explored alongside it. This leads to our central question:

\definecolor{agentgray}{HTML}{F7F8FA}
\definecolor{agentblue}{HTML}{6B83A6}

\begin{tcolorbox}[
    colback=agentgray,
    colframe=agentgray,
    borderline west={2pt}{0pt}{agentblue},
    boxrule=0pt,
    arc=1.5mm,
    left=3mm,
    right=3mm,
    top=2mm,
    bottom=2mm
]
\centering
\emph{In test-time search on a given problem, which previously generated solutions\\
should we explore in the same batch to advance the discovery frontier?}
\end{tcolorbox}

We formulate solution reuse as a batch allocation problem. Our analysis shows that one-step expected discovery gain has diminishing returns over the selected solutions, motivating joint allocation rather than independent ranking. \emph{Distributional frontier-tail quality} (\DFT) evaluates reuse potential from the best outcome of each previously allocated rollout bundle, rather than the reward of the existing solution. It scores these outcomes relative to historical offspring rewards, accounting for bundle size, so parents receive dense scores even when improvements beyond the current frontier are rare.

\begin{figure}[t]
    \centering
    \vspace{-2em}
    \includegraphics[width=\linewidth]{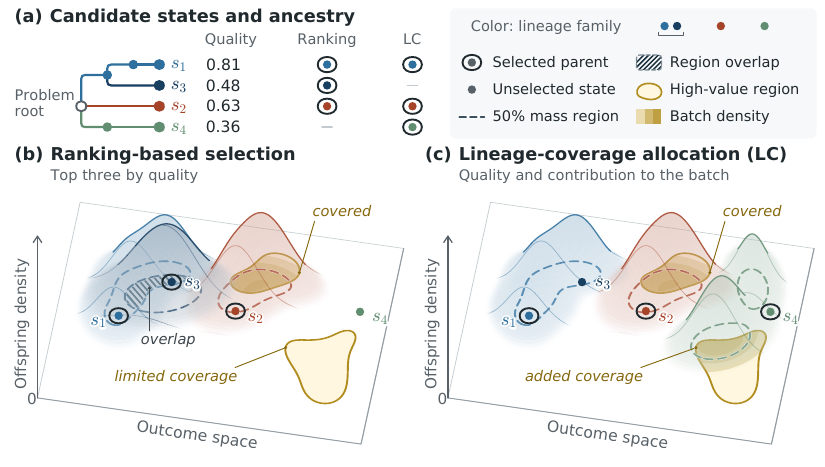}
    \caption{\textbf{Schematic of parent quality and batch allocation.}
    (a) Candidate states, quality scores, and ancestry; columns mark the parents
    selected by ranking and lineage-coverage allocation (LC).
    (b,c) Rings mark selected parents; surfaces show their offspring densities.
    Dashed contours enclose 50\% probability mass, and hatching marks overlap.
    Replacing \(s_3\) with \(s_4\) reduces overlap among the selected offspring
    distributions while retaining \(s_1,s_2\). Gold intensity indicates mean
    offspring density across selected parents in potential high-value regions.}
    \label{fig:parent-quality-and-batch-allocation}
    \vspace{-1em}
\end{figure}

\emph{Lineage coverage} (LC) uses shared ancestry in the search tree to represent structural similarity among candidate solutions. \LCDFT{} combines DFT quality with lineage coverage in a submodular optimization objective, reducing the marginal value of reusing solutions whose inherited structure is already well represented in the batch (Figure~\ref{fig:parent-quality-and-batch-allocation}). Repeatedly expanding a promising solution across steps can remain valuable; LC addresses the separate question of which solutions should be expanded together.

On Qwen3-8B \citep{qwen2025qwen3}, joint allocation improves mean scores on most problems relative to DFT ranking, even though fewer of its bundles reach the same quality threshold (Table~\ref{tab:main-results}; Appendix Table~\ref{tab:offspring-quality}). Program and search-tree analyses link reduced lineage overlap to greater semantic diversity among selected parents and lower semantic overlap among their offspring (Figure~\ref{fig:lineage-construction-diversity}), while search trajectories reveal later breakthroughs from sustained exploration (Figure~\ref{fig:erdos-search-mechanism}). With Qwen3.8-27B \citep{qwen2026qwen38}, \LCDFT{} sets new records for Circle-32 packing and TriMul latency on H200. It matches or surpasses the 120B reference results on eight of ten problems with half or the same number of rollouts (Table~\ref{tab:best-known-results}).

\section{From Frontier Improvement to Batch Allocation}
\label{sec:theory}

\subsection{Parent-conditioned rollout bundles}

We study scientific discovery problems specified by a description \(d\), an executable verifier, and a scalar reward. At step \(t\), a buffer \(\mathcal H_t\) stores previously generated states, each containing a candidate solution and its reuse metadata. Selecting a parent \(s\) combines its solution and recorded verifier value with the shared problem description and generation instructions. The language model generates thinking tokens followed by code, which the environment parses and evaluates as an offspring state.

For example, in the Erd\H{o}s minimum-overlap problem, the selected parent's certificate code conditions the generation of a modified construction, whose upper bound is recomputed by the verifier. Appendix~\ref{app:prompt-example} reproduces a complete prompt.

We write \(R(x)\) for the higher-is-better reward of offspring \(x\). The cold-start prior ranks states by their value \(V(s)\), which induces the same ordering as \(R\) for valid generated states but may use a different numerical scale (Appendix~\ref{app:dft-details}).

The selector chooses \(S_t\subseteq\mathcal H_t\) with \(|S_t|=K\). Each selected parent receives the same bundle budget \(n\). For \(s\in S_t\), denote its conditionally sampled offspring by \(X_{s,t}^{(1)},\ldots,X_{s,t}^{(n)}\). The maximum offspring reward in the bundle is
\begin{equation}
B_{s,t}=\max_{1\le j\le n}R\!\left(X_{s,t}^{(j)}\right).
\label{eq:bundle-best}
\end{equation}
All probabilities below condition on the information available immediately before selection at step \(t\); the conditioning is suppressed for readability. During rollout generation, the model parameters and selected parent contexts remain fixed. New offspring affect parent selection only in subsequent batches. Model parameters may also be updated between batches.

\begin{table}[!t]
\vspace{-2em}
\centering
\caption{Best solutions found by LC-DFT with Qwen3.8-27B, alongside best-known records and best literature results.}
\label{tab:best-known-results}
\fontsize{8.5}{9.5}\selectfont
\setlength{\tabcolsep}{2pt}
\renewcommand{\arraystretch}{1.0}
\begin{tabular}{@{}m{0.105\linewidth}m{0.115\linewidth}>{\centering\arraybackslash}m{0.18\linewidth}>{\centering\arraybackslash}m{0.195\linewidth}>{\centering\arraybackslash}m{0.15\linewidth}>{\centering\arraybackslash}m{0.07\linewidth}>{\centering\arraybackslash}m{0.075\linewidth}@{}}
\toprule
\multirow{2}{*}{Domain} & \multirow{2}{*}{Problem} & \multirow{2}{*}{Best-known result} & \multirow{2}{*}{\shortstack{Best literature\\(120B)}} & \multirow{2}{*}{\shortstack{Ours\\(27B)}} & \multicolumn{2}{c@{}}{vs. literature} \\
\cmidrule(l){6-7}
 & & & & & Result & Budget \\
\midrule
\multirow[t]{5}{=}{\scriptsize\itshape Mathematical\\construction} & \resulttask{Erd\H{o}s}{\downarrow}{Upper bound} & \resultsource{\textbf{0.38085857}}{\citet{einsteinarena_erdos}} & \resultsource{0.380868}{SimpleTES~\citeyearpar{ye2026simpletes}} & 0.38086449 & \(\checkmark\) & \(0.5\times\) \\[2pt]
 & \resulttask{AC1}{\downarrow}{Upper bound} & \resultsource{\textbf{1.50274365}}{\citet{einsteinarena_ac1}} & \resultsource{1.50287}{TTT-Discover~\citeyearpar{yuksekgonul2026learning}} & 1.50291954 & & \(1\times\) \\[2pt]
 & \resulttask{AC2}{\uparrow}{Lower bound} & \resultsource{\textbf{0.96359}}{\citet{einsteinarena_ac2}} & \resultsource{0.962694}{SimpleTES~\citeyearpar{ye2026simpletes}} & 0.95854 & & \(0.5\times\) \\[2pt]
 & \resulttask{Circle 26}{\uparrow}{Sum of radii} & \resultsource{\textbf{2.635983084919}}{Packomania~\citeyearpar{specht2026packomania}} & \resultsource{2.635983}{SimpleTES~\citeyearpar{ye2026simpletes}} & 2.635983084917 & \(=\) & \(0.5\times\) \\[2pt]
 & \resulttask{Circle 32}{\uparrow}{Sum of radii} & \resultsource{2.939572771205}{Packomania~\citeyearpar{specht2026packomania}} & \resultsource{2.939572}{SimpleTES~\citeyearpar{ye2026simpletes}} & \textbf{2.939572771206} & \(\checkmark\) & \(0.5\times\) \\
\midrule
\multirow[t]{2}{=}{\scriptsize\itshape GPU-kernel\\optimization} & \resulttask{TriMul}{\downarrow}{H200, $\mu$s} & \resultsource{1064.9 (H100)}{\citet{gpumode_trimul_leaderboard}} & \shortstack{1020.0 (H200)\\[-1pt]1122.0 (H100)\\[-1pt]{\scriptsize SimpleTES~\citeyearpar{ye2026simpletes}}} & \textbf{881.7} & \(\checkmark\) & \(0.5\times\) \\[2pt]
 & \resulttask{MLA}{\downarrow}{H200, $\mu$s} & \resultsource{1787.5 (MI300)}{\citet{gpumode_mla_leaderboard}} & \resultsource{1876.9\textsuperscript{\(\star\)}}{TTT-Discover~\citeyearpar{yuksekgonul2026learning}} & \textbf{1188.8} & \(\checkmark\) & \(1\times\) \\
\midrule
\multirow[t]{2}{=}{\scriptsize\itshape Heuristic\\programming} & \resulttask{AHC039}{\uparrow}{Geometry} & \resultsource{\textbf{589,491}\textsuperscript{C}}{AtCoder~\citeyearpar{atcoder2024ahc039}} & \resultsource{567,062\textsuperscript{C}}{TTT-Discover~\citeyearpar{yuksekgonul2026learning}} & 575,374\textsuperscript{C} & \(\checkmark\) & \(1\times\) \\[2pt]
 & \resulttask{AHC058}{\uparrow}{Scheduling} & \resultsource{\textbf{851,484,676}\textsuperscript{C}}{AtCoder~\citeyearpar{atcoder2025ahc058}} & \resultsource{848,414,228\textsuperscript{C}}{TTT-Discover~\citeyearpar{yuksekgonul2026learning}} & 848,449,469\textsuperscript{C} & \(\checkmark\) & \(1\times\) \\
\midrule
\multirow[t]{2}{=}{\scriptsize\itshape Single-cell\\denoising} & \resulttask{PBMC}{\uparrow}{Denoising score} & \resultsource{\textbf{0.71}}{SimpleTES~\citeyearpar{ye2026simpletes}} & \resultsource{\textbf{0.71}}{TTT-Discover~\citeyearpar{yuksekgonul2026learning}} & \textbf{0.71} & \(=\) & \shortstack{\(1\times\)\\[-1pt]\(0.5\times\)} \\[2pt]
 & \resulttask{Tabula}{\uparrow}{Denoising score} & \resultsource{\textbf{0.74}}{SimpleTES~\citeyearpar{ye2026simpletes}} & \resultsource{\textbf{0.74}}{SimpleTES~\citeyearpar{ye2026simpletes}} & \textbf{0.74} & \(=\) & \(0.5\times\) \\
\bottomrule
\end{tabular}
\par\smallskip
\parbox{0.95\linewidth}{\footnotesize\raggedright
\(\checkmark\) and \(=\) indicate improvement and a tie at the reported precision, respectively, against the best comparable literature result listed in either reference column. Our circle-packing values are certified feasible lower bounds, rounded downward to 12 decimal places. For denoising, the best-known scores are also attained by the cited literature. Budget is ours/reference: \(25{,}600\) rollouts for ours and TTT-Discover, and \(51{,}200\) by default for SimpleTES. Published values retain their original precision; TTT-Discover and SimpleTES entries use gpt-oss-120B. C: AtCoder verification. \(\star\) Unmodified public programs re-evaluated on H200. Sources, model details, and broader comparisons: Appendix~\ref{app:external-result-references}; run budgets: Appendix~\ref{app:best-result-reporting}.}
\end{table}

\subsection{From discovery to one-step batch allocation}

Let \(b_0\) be the best reward in the initial buffer. Producing a state \(s\) with \(R(s)>b_0\) is a \emph{discovery event}, and \(R(s)-b_0\) is its \emph{discovery magnitude}. At selection step \(t\in\{1,\ldots,T\}\), \(b_{t-1}\) is the best reward found before selecting parent set \(S_t\), and \(b_t\) is the frontier after its rollout bundles are evaluated. For any parent set \(S\) considered at step \(t\), define its \emph{batch discovery gain} as
\begin{equation}
I_t(S)
:=
\left(\max_{s\in S}B_{s,t}-b_{t-1}\right)_+,
\qquad
b_t=b_{t-1}+I_t(S_t).
\label{eq:frontier-update-and-batch-gain}
\end{equation}
Across \(T\) steps, these gains telescope to \(b_T-b_0=\sum_{t=1}^{T}I_t(S_t)\), the magnitude of the best discovery found.

Each batch produces new solutions and updates the buffer, changing the next allocation problem. Optimizing the full horizon would require predicting this evolving search process. We instead solve the allocation at the current step and repeat after each batch. Given the current buffer and model, the ideal one-step allocation is
\begin{equation}
S_t^\star
\in
\arg\max_{\substack{S\subseteq\mathcal H_t\\|S|=K}}
\mathbb E[I_t(S)].
\label{eq:one-step-allocation}
\end{equation}
For any reward threshold \(\tau\), write
\(
U_t(S;\tau)
:=
\Pr[\max_{s\in S}B_{s,t}>\tau]
\)
for the probability that the selected batch exceeds \(\tau\). The discovery gain is the amount, if any, by which the realized batch maximum exceeds the current frontier:
\[
\left(\max_{s\in S}B_{s,t}-b_{t-1}\right)_+
=
\int_{b_{t-1}}^\infty
\mathbf 1\!\left\{\max_{s\in S}B_{s,t}>\tau\right\}d\tau.
\]
Only thresholds at or above the frontier and below the batch maximum contribute to the integral. Taking expectations gives the tail representation
\begin{equation}
\mathbb E[I_t(S)]
=
\int_{b_{t-1}}^{\infty}
U_t(S;\tau)\,d\tau.
\label{eq:improvement-tail-identity}
\end{equation}
\Eqref{eq:one-step-allocation} therefore selects the parent set with the largest area under its threshold-hit probability curve above the current frontier. The value \(U_t(S;b_{t-1})\) gives only the probability of any strict advance; integrating over higher thresholds additionally accounts for how far the batch is expected to advance.

\begin{figure}[!t]
    \centering
    \vspace{-2em}
    \includegraphics[width=\linewidth]{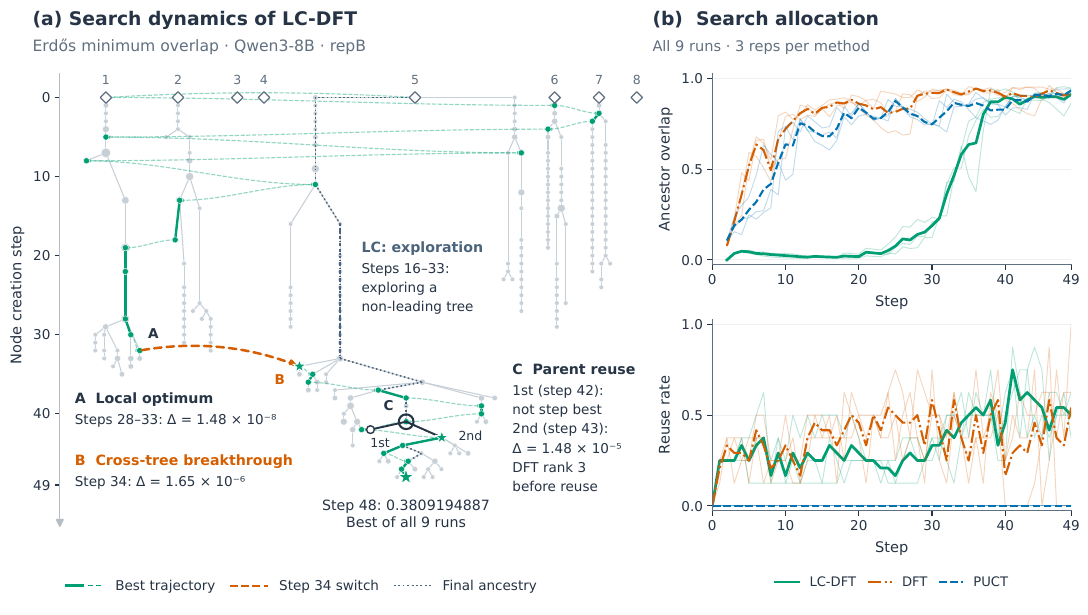}
    \caption{\textbf{Branch exploration and parent reuse on Erd\H{o}s.}
    (a) Selected-parent ancestry in LC-DFT repB.
    A--C mark a plateau in the leading branch, a breakthrough from another tree, and a later improvement from reusing the same parent.
    At C, 1st/2nd identify the best offspring from that parent's first and second rollout bundles.
    Solid green segments follow best continuations; dashed arrows link changes of best representative, and dotted paths trace the final solution's ancestry.
    Gray-node area reflects how often a parent is selected.
    (b) Shared ancestry within batches and parent reuse across steps for all nine 8B runs.
    Thin lines show individual runs; thick lines show means of three runs per method.}
    \label{fig:erdos-search-mechanism}
    \vspace{-2mm}
\end{figure}

\subsection{Set structure of the ideal utility}

For a fixed threshold \(\tau\), \(U_t(S;\tau)\) is the probability of a union of parent-level threshold-hit events.

\begin{lemma}[Submodularity of threshold batch utility]
\label{lem:threshold-utility-submodular}
For fixed \(t\) and \(\tau\), with \(U_t(\varnothing;\tau)=0\), the set function \(U_t(\cdot;\tau)\) is normalized, monotone, and submodular.
\end{lemma}
For \(s\notin S\), the marginal contribution is
\begin{equation}
U_t(S\cup\{s\};\tau)-U_t(S;\tau)
=\Pr\!\left[B_{s,t}>\tau,\;\max_{u\in S}B_{u,t}\le\tau\right].
\label{eq:ideal-threshold-marginal}
\end{equation}
The added parent contributes only when it exceeds the threshold and every selected parent fails to do so.
\Eqref{eq:improvement-tail-identity} is a nonnegative integral of the threshold utilities in Lemma~\ref{lem:threshold-utility-submodular}, so the ideal expected discovery gain \(\mathbb E[I_t(S)]\) has the same properties. The set structure thus arises from the discovery objective itself: selecting parents solely by their singleton hit probabilities discards the overlap among their threshold-hit events. Appendix~\ref{app:event-marginal} gives the full event-algebra derivation.

\subsection{Distributional frontier-tail surrogate}

Although the ideal objective has the desired set structure, evaluating \Eqref{eq:improvement-tail-identity} before allocation requires the unobserved upper tail of every candidate's future bundle outcomes. Historical bundle maxima do not directly populate the region above the current frontier \(b_{t-1}\). We therefore replace equal weighting per unit reward above the frontier with a distribution of bundle-scale thresholds constructed from historical rewards.

Let \(Z_t\) be a reward sampled from the offspring rewards recorded before step \(t\), with \(F_t(y)=\Pr(Z_t<y)\). Draw \(n\) independent rewards from this distribution and take their maximum:
\begin{equation}
\widetilde B_t
=
\max_{1\le j\le n}Z_t^{(j)},
\qquad
\Pr(\widetilde B_t<y)=F_t(y)^n.
\label{eq:historical-comparison-maximum}
\end{equation}
The maximum is below \(y\) exactly when all \(n\) draws are below \(y\). Thus \(\widetilde B_t\) is a historical comparison maximum on the same best-of-\(n\) scale as an actual parent bundle. Let \(H_{t,n}\) denote its distribution, and draw \(\widetilde B_t\) independently of the future parent bundles. The surrogate changes the threshold weighting from
\begin{equation}
\underbrace{
\int_{b_{t-1}}^\infty U_t(S;\tau)\,d\tau
}_{\text{ideal expected discovery gain}}
\quad\longrightarrow\quad
\underbrace{
\overline U_t(S)
:=
\int U_t(S;\tau)\,dH_{t,n}(\tau)
}_{\text{historical bundle-threshold surrogate}}
=
\Pr\!\left[\max_{s\in S}B_{s,t}>\widetilde B_t\right].
\label{eq:distributional-batch-utility}
\end{equation}
The left side weights all reward thresholds above the current frontier by their width. The right side instead averages threshold-hit utility over the historical bundle scale, providing graded comparisons even when no historical bundle exceeds \(b_{t-1}\). By Lemma~\ref{lem:threshold-utility-submodular}, this nonnegative average is also normalized, monotone, and submodular.

For a singleton parent, the resulting population distributional frontier-tail (DFT) quality is
\begin{equation}
q_t(s)
:=
\overline U_t(\{s\})
=
\Pr(B_{s,t}>\widetilde B_t)
=
\mathbb E_{B_{s,t}}\!\left[F_t(B_{s,t})^n\right].
\label{eq:population-dft-quality}
\end{equation}
Reducing the distributional set problem to independent singleton selection gives the modular surrogate
\begin{equation}
\overline U_t^{\mathrm{mod}}(S)
:=
\sum_{s\in S}q_t(s).
\label{eq:modular-singleton-surrogate}
\end{equation}
For \(q_t(s)>0\), define the distributional overlap
\begin{equation}
o_t(s,S)
:=
\Pr\!\left[
\max_{u\in S}B_{u,t}>\widetilde B_t
\,\middle|\,
B_{s,t}>\widetilde B_t
\right],
\label{eq:distributional-overlap}
\end{equation}
and set \(o_t(s,S)=0\) when \(q_t(s)=0\). The exact marginal of the distributional surrogate is then
\begin{equation}
\overline U_t(S\cup\{s\})-\overline U_t(S)
=
q_t(s)\bigl[1-o_t(s,S)\bigr].
\label{eq:distributional-batch-marginal}
\end{equation}
Taking the top \(K\) parents by \(q_t(s)\) maximizes \Eqref{eq:modular-singleton-surrogate} but ignores the set-dependent overlap factor. Section~\ref{sec:dft} constructs DFT quality from bundle outcomes previously observed for each parent. The search tree supplies a structural proxy for \(o_t(s,S)\): parents with many shared ancestors carry related intermediate solutions into generation, so their offspring can revisit similar outcomes and failure modes. LC uses this ancestry to discount redundant reuse of structurally similar solutions within the batch.

\section{Frontier-Tail Parent Selection}
\label{sec:method}

\subsection{Distributional frontier-tail quality}
\label{sec:dft}

Before selection at step \(t\), let \(\mathcal R_t\) be the multiset of finite offspring rewards from eligible historical parent bundles, and let \(\widehat F_t\) be its regularized empirical percentile (Appendix~\ref{app:dft-details}).

For eligible historical bundle \(i\), let \(B_i\) be its largest finite offspring reward. Its selection-time utility uses the best-of-\(n\) transform in \Eqref{eq:population-dft-quality}:
\begin{equation}
u_{i,t}=\widehat F_t(B_i)^n.
\label{eq:bundle-tail-utility}
\end{equation}
A completed bundle with no finite offspring reward receives \(u_{i,t}=0\). At each selection step, all historical utilities are recomputed against the current reward distribution.

Let \(\mathcal E_t(s)\) contain historical bundles whose recorded parent state is exactly \(s\). For cold start, let \(\pi_t(s)\) be the descending midrank percentile of the higher-is-better state value \(V(s)\) among selectable states in \(\mathcal H_t\). The DFT reuse score is
\begin{equation}
q_t^{\mathrm{DFT}}(s)
=
\begin{cases}
\displaystyle
\frac{1}{|\mathcal E_t(s)|}
\sum_{i\in\mathcal E_t(s)}u_{i,t},
& |\mathcal R_t|\ge n\ \text{and}\ |\mathcal E_t(s)|>0,\\[1.2em]
c_{\mathrm{prior}}\,\pi_t(s),
& \text{otherwise},
\end{cases}
\label{eq:dft-quality}
\end{equation}
with \(c_{\mathrm{prior}}=0.5\). This cold-start scale lets strong untried states compete with parents whose observed bundles have ordinary utility. Once a parent has been expanded, its mean transformed bundle maximum determines subsequent reuse. DFT uses outcomes from that parent alone; lineage enters through batch allocation. Appendix~\ref{app:dft-details} gives the prior's rank convention, its scale, and the ordering of tied scores.

\subsection{Search-tree representation}

A discovery problem can begin from multiple seed states. For allocation, we represent those seeds by a shared abstract problem root \(r_\star\). For candidate \(s\), let \(P^\star(s)\) contain \(r_\star\) followed by the generated ancestors of \(s\), excluding \(s\) itself. Set \(d(r_\star)=0\); generated descendants have depths \(1,2,\ldots\). If \(d_s\) is the generation depth of \(s\) and \(d(v)\) the depth of feature \(v\), define harmonic weights and their normalization:
\begin{equation}
\widetilde\phi_s(v)=\frac{1}{1+d_s-d(v)},
\qquad
\phi_s(v)=
\frac{\widetilde\phi_s(v)}
{\sum_{v'\in P^\star(s)}\widetilde\phi_s(v')}.
\label{eq:lineage-features}
\end{equation}
We set \(\phi_s(v)=0\) outside \(P^\star(s)\). The feature mass is nonnegative and sums to one. Recent ancestors receive larger weight because they represent more closely shared search history. An ancestor remains part of a state's path even after leaving the selectable buffer. Seed states and their first-generation offspring have only the shared-root feature; deeper states also carry features of their generated ancestors.

\subsection{Lineage-coverage allocation}

LC accepts any singleton quality \(q_t(s)\in[0,1]\); \LCDFT{} sets \(q_t(s)=q_t^{\mathrm{DFT}}(s)\). Summing over ancestor features on the paths of buffered states, we use the quality-weighted max-coverage function
\begin{equation}
\mathcal C_t(S)
=
\sum_v\max_{s\in S}q_t(s)\phi_s(v),
\label{eq:max-coverage-objective}
\end{equation}
where the maximum over an empty set is zero. Because the lineage features sum to one, this function is singleton-normalized: \(\mathcal C_t(\{s\})=q_t(s)\). For each ancestor feature, the maximum retains only the strongest selected contribution. Adding another parent from an already represented branch therefore produces a smaller coverage gain. Appendix~\ref{app:coverage-instantiation} gives the corresponding greedy update.

For selected set \(S\), write \(\Delta_{\mathcal C_t}(s\mid S)=\mathcal C_t(S\cup\{s\})-\mathcal C_t(S)\). Submodularity and singleton normalization imply \(0\le\Delta_{\mathcal C_t}(s\mid S)\le q_t(s)\). For \(q_t(s)>0\), define the structural saturation
\begin{equation}
\eta_t(s,S)
=
1-\frac{\Delta_{\mathcal C_t}(s\mid S)}{q_t(s)}
\label{eq:structural-saturation}
\end{equation}
as the share of singleton coverage already absorbed by \(S\). We set \(\eta_t(s,S)=0\) when \(q_t(s)=0\).

In \Eqref{eq:distributional-batch-marginal}, a parent contributes only when its bundle exceeds the historical comparison threshold and none of the selected bundles does. LC uses the quality-weighted lineage coverage that the parent adds to the selected set as a proxy for this marginal contribution. The allocation weight \(\lambda_t\in[0,1]\) controls how strongly shared lineage discounts the singleton score:
\begin{align}
\Delta_t(s\mid S)
&=
q_t(s)\bigl[1-\lambda_t\eta_t(s,S)\bigr]\nonumber\\
&=
(1-\lambda_t)q_t(s)
+\lambda_t\Delta_{\mathcal C_t}(s\mid S).
\label{eq:lc-marginal}
\end{align}
The parameter \(\lambda_t\) controls how strongly search-tree saturation changes the current batch. At zero, LC recovers top-\(K\) selection under \(q_t\); at one, it uses the full structural coverage marginal. The corresponding set objective is
\begin{equation}
J_t(S)
=
(1-\lambda_t)\sum_{s\in S}q_t(s)
+\lambda_t\mathcal C_t(S).
\label{eq:lc-objective}
\end{equation}

With qualities and \(\lambda_t\in[0,1]\) fixed within the batch, \(J_t\) is monotone submodular, so greedy allocation attains the standard \((1-1/e)\) guarantee under \(|S|\le K\) \citep{nemhauser1978analysis}. Appendix~\ref{app:lc-proof} states and proves Theorem~\ref{thm:lc-submodular}.

\begingroup
\makeatletter
\let\lc@algorithm@style\fst@algorithm
\def\fst@algorithm{%
  \lc@algorithm@style
  \let\lc@float@pre\@fs@pre
  \def\@fs@pre{\vspace{-2em}\lc@float@pre}%
}
\makeatother
\begin{figure}[t]
\centering
\begin{minipage}{0.9\linewidth}
\begin{algorithm}[H]
\caption{Lineage-Coverage Parent Allocation}
\label{alg:lc-allocation}
\begin{algorithmic}[1]
\Require \begin{tabular}[t]{@{}l@{}}
eligible buffer \(\mathcal H_t\) with \(|\mathcal H_t|\ge K\), qualities \(q_t\), coverage \(\mathcal C_t\);\\
batch size \(K\), allocation weight \(\lambda_t\)
\end{tabular}
\State \(S\gets\varnothing\)
\For{\(i=1,\ldots,K\)}
  \ForAll{\(s\in\mathcal H_t\setminus S\)}
    \State \(\delta_i(s)\gets
    (1-\lambda_t)q_t(s)+\lambda_t\Delta_{\mathcal C_t}(s\mid S)\)
  \EndFor
  \State \(s^\star\gets\arg\max_{s\in\mathcal H_t\setminus S}\delta_i(s)\)
  \State \(S\gets S\cup\{s^\star\}\)
\EndFor
\State \Return \(S\)
\end{algorithmic}
\end{algorithm}
\end{minipage}
\end{figure}
\endgroup

Singleton normalization makes the first selected parent independent of \(\lambda_t\); structural coverage changes the allocation from the second slot onward. We use a predetermined sigmoid schedule for the allocation weight that decreases over the run, emphasizing tree coverage early and DFT quality after direct parent-reuse evidence has accumulated. This weight changes only greedy allocation, not DFT quality. LC scores and allocates over the full eligible buffer. Appendix~\ref{app:protocol-details} gives its exact definition.

\section{Experiments}
\label{sec:experiments}

\subsection{Experimental Setup}

We evaluate ten search problems: five mathematical construction problems, two GPU-kernel optimization problems, two AtCoder heuristic-programming problems, and single-cell RNA-seq denoising. We use Qwen3-8B to compare parent-selection methods and Qwen3.8-27B to obtain the strongest verified LC-DFT solutions. For denoising, we report Pancreas search MSE and evaluate selected programs on held-out PBMC and Tabula data.

Our PUCT baseline reproduces the parent selector in the released TTT-Discover codebase, retaining the code's heuristic constraint (Appendix~\ref{app:puct-baseline}). DFT selects the top \(K\) parents by distributional frontier-tail score, while LC-DFT uses the same DFT estimator and its hyperparameters for joint lineage-coverage allocation. Each method generates its own search and training trajectory.

Our main experiments with both models use \(50\) steps, selecting \(K=8\) parents with \(n=64\) rollouts each, for \(25{,}600\) attempts per run. For 8B, we report mean scores over three runs (Table~\ref{tab:main-results}). For 27B, we conduct one complete search per problem and report the best verified solution found during that search (Table~\ref{tab:best-known-results}). Scores retain each problem's native metric and direction. We follow TTT-Discover's problem configurations and adapt training and generation budgets to available resources; Appendices~\ref{app:compute-resources}--\ref{app:best-result-reporting} give the settings and evaluation protocols.

\subsection{Main Results}

\begin{table}[!t]
\vspace{-2em}
\centering
\caption{Qwen3-8B method comparison. Our results are means over three runs; Tabula entries show completed evaluations out of three.}
\label{tab:main-results}
\normalsize
\renewcommand{\resulttask}[3]{%
  \textbf{#1}~\resultarrow{#2}\enspace{\footnotesize\itshape #3}%
}
\setlength{\tabcolsep}{4pt}
\renewcommand{\arraystretch}{1.05}
\begin{tabular}{@{}lrrr@{}}
\toprule
Problem & TTT-Discover / PUCT & DFT & LC-DFT \\
\midrule
\resulttask{Erd\H{o}s}{\downarrow}{Upper bound} & 0.38097148\textsuperscript{\(*,\dagger\)} & 0.38094456 & \textbf{0.38092301} \\
\resulttask{AC1}{\downarrow}{Upper bound} & 1.50525 & 1.50488485 & \textbf{1.50475789} \\
\resulttask{AC2}{\uparrow}{Lower bound} & 0.9472 & 0.94699 & \textbf{0.94885} \\
\resulttask{Circle 26}{\uparrow}{Sum of radii} & 2.635983084917\textsuperscript{\S} & 2.635417627248 & \textbf{2.635983084918} \\
\resulttask{Circle 32}{\uparrow}{Sum of radii} & 2.939572771200\textsuperscript{\S} & \textbf{2.939572771206} & \textbf{2.939572771206} \\
\resulttask{TriMul}{\downarrow}{H200, $\mu$s} & 6554.2\textsuperscript{\(*\)} & \textbf{5367.0} & 6667.8 \\
\resulttask{MLA}{\downarrow}{H200, $\mu$s} & 3543.5\textsuperscript{\(*\)} & \textbf{3524.8} & 3573.4 \\
\resulttask{AHC058}{\uparrow}{Scheduling} & 761,532,973\textsuperscript{\(*\)} & 758,789,165 & \textbf{766,321,006} \\
\addlinespace[2pt]
\resulttask{Denoising}{\downarrow}{Pancreas MSE} & 0.174916\textsuperscript{\(*\)} & 0.175574 & \textbf{0.173580} \\
\resulttask{Denoising}{\uparrow}{PBMC} & 0.69\textsuperscript{\(*\)} & \textbf{0.70} & \textbf{0.70} \\
\resulttask{Denoising}{\uparrow}{Tabula} & 0.72\textsuperscript{\(*,\ddagger\)} (2/3) & 0.73\textsuperscript{\(\ddagger\)} (2/3) & \textbf{0.73} (3/3) \\
\bottomrule
\end{tabular}
\par\smallskip
\parbox{\linewidth}{\footnotesize\raggedright
$*$ Our reproduction of PUCT; unmarked baselines are reported by \citet{yuksekgonul2026learning}. \S\ Verified Circle constructions, rounded downward to 12-decimal lower bounds (Appendix~\ref{app:circle-feasibility}). Generation budgets are listed in Appendix Table~\ref{tab:experiment-settings}; repetition counts and score aggregation appear in Appendix~\ref{app:run-budgets}. AHC uses public-case means multiplied by 150. \(\dagger\) The reported Erd\H{o}s bound is 0.380932 (program estimate); our scores use recomputed C5. \(\ddagger\) Conditional means over two completed Tabula evaluations, excluding one 1200\,s timeout per method. Bold marks the best comparable result at displayed precision among complete evaluation groups.}
\vspace{-1em}
\end{table}

With Qwen3-8B, \LCDFT{} improves mean scores over both TTT-Discover/PUCT and DFT on Erd\H{o}s, AC1, AC2, and AHC058 (Table~\ref{tab:main-results}), while DFT achieves the lowest mean GPU-kernel latencies. In denoising, LC-DFT has the lowest mean Pancreas MSE and completes all three Tabula evaluations, versus two for each other selector. The fraction of bundles reaching the shared median threshold is lower for LC-DFT than for DFT on all nine problems, yet LC-DFT achieves better mean scores on six (Appendix Table~\ref{tab:offspring-quality}). Appendix Table~\ref{tab:per-run-results} provides individual-run results and standard deviations; Appendix Figure~\ref{fig:best-so-far-trajectories} shows the search trajectories.

With Qwen3.8-27B, \LCDFT{} matches or surpasses the 120B references on eight of ten problems (Table~\ref{tab:best-known-results}), using the same rollout budget as TTT-Discover and half the default SimpleTES budget. For Circle-32 packing, \LCDFT{} sets a new record: rounding the sum of radii of our exactly verified construction downward gives a lower bound of \(2.939572771206\), strictly above Packomania's published \(2.939572771205\) \citep{specht2026packomania}. Appendix~\ref{app:mathematical-constructions} shows the construction. Our TriMul kernel sets a new H200 latency record of \(881.7\,\mu\mathrm{s}\); the GPU MODE H100 leaderboard winner took \(954.1\,\mu\mathrm{s}\) in our H200 evaluation (Appendix Figure~\ref{fig:trimul-kernel-latencies}). On MLA, our kernel reduces latency by \(36.7\%\) relative to the fastest released TTT-Discover program re-evaluated on H200.

With the DFT scoring rule held fixed, LC-DFT achieves better mean scores than a simple diversity rule on both Erd\H{o}s and AHC058 (Appendix Table~\ref{tab:allocation-ablations}a). LC can also use PUCT scores in place of DFT (Appendix Table~\ref{tab:singleton-quality-ablation}). At the same rollout budget, LC-DFT without test-time training achieves a lower mean bound on Erd\H{o}s and a higher mean score on AHC058 than PUCT with test-time training. Enabling test-time training further improves LC-DFT's mean performance on both problems (Appendix Table~\ref{tab:training-ablation}).

\subsection{From Lineage Diversity to Offspring Diversity}
\label{sec:offspring-diversity}

Across 69 Qwen3-8B runs on nine problems, LC-DFT has lower mean ancestor overlap than DFT on every problem and PUCT on all five problems with recorded PUCT trees (Appendix Table~\ref{tab:search-tree-summary}).

\begin{figure}[t]
    \centering
    \vspace{-2em}
    \includegraphics[width=\linewidth]{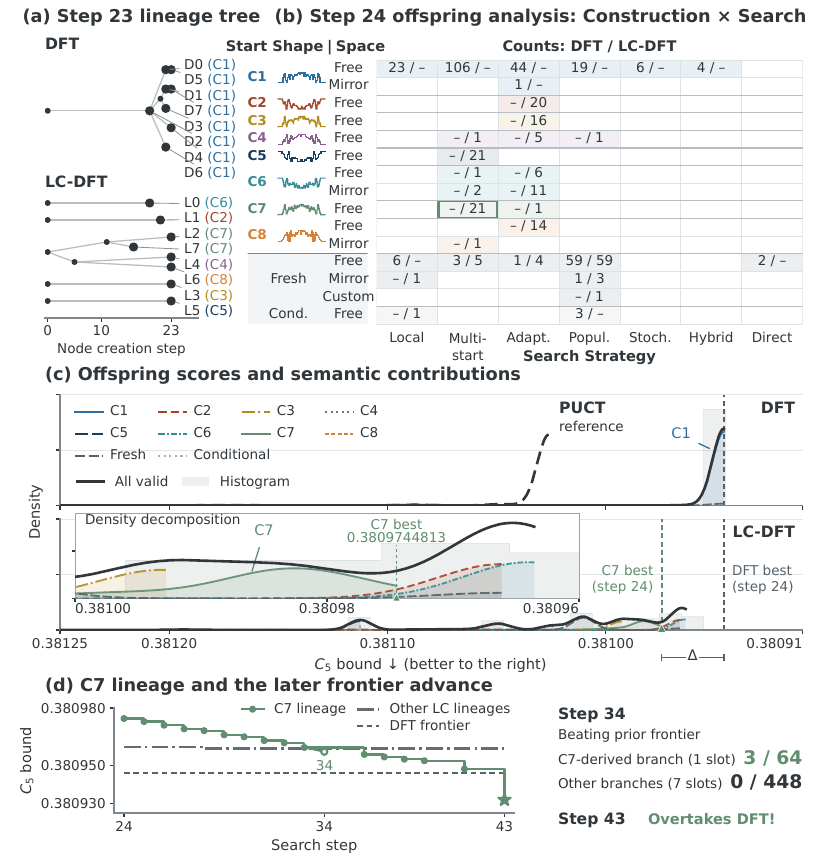}
    \caption{\textbf{Lineage, offspring semantics, and later progress on Erd\H{o}s.}
    Qwen3-8B, repB.
    (a) Ancestry of the parents selected at step 24.
    (b) Offspring counts by starting construction, variable constraints, and search strategy, shown as DFT / LC-DFT; C1--C8 identify groups of starting constructions.
    (c) Score densities and contributions from each starting-construction group; PUCT provides a reference curve.
    (d) Progress of the C7-derived branch alongside the DFT frontier and the frontier of other LC-DFT lineages.}
    \label{fig:lineage-construction-diversity}
\end{figure}

Figure~\ref{fig:lineage-construction-diversity} examines the semantics of all 473 valid offspring programs from the DFT and LC-DFT batches at step 24 of Erd\H{o}s repB. The inherited constructions searched by these programs form one group under DFT and seven under LC-DFT. The mean overlapping coefficient \citep{inman1989overlapping} between parents' offspring distributions over semantic groups is \(0.301\) for DFT and \(0.158\) for LC-DFT. Here, similar optimization strategies operate on different constructions, producing distinct regions of the offspring score distribution. Appendix~\ref{app:offspring-semantics} gives the classification and statistics; Section~\ref{sec:search-dynamics} follows the C7-derived branch's subsequent breakthrough.

\subsection{Search Dynamics}
\label{sec:search-dynamics}

Lower within-batch overlap coexists with productive reuse across steps: reused parents produce new global bests in 26 of 27 DFT runs and all 27 LC-DFT runs across nine problems.

Figure~\ref{fig:erdos-search-mechanism} follows Erd\H{o}s LC-DFT repB. While the leading branch nearly stalls during steps 28--33, LC continues selecting the C7-derived branch despite its parents ranking outside the top eight by DFT quality at steps 25--34. At step 34, coverage brings a parent ranked 18th by DFT into the batch. Its 64 attempts produce all three offspring that improve on the previous frontier, lowering the bound by \(1.65\times10^{-6}\); none of the other 448 attempts improves the bound. At step 41, the same branch doubles its construction resolution from 100 to 200 heights. The parent selected at step 42 produces offspring that improve on its own construction without advancing the frontier. At step 43, that same parent ranks third by DFT score, high enough to be selected again by ranking alone. Its second bundle lowers the global bound by \(1.48\times10^{-5}\), producing an offspring on the final solution's ancestor chain. Across the three LC-DFT runs, low ancestry overlap early in search gives way to greater concentration later, consistent with the decreasing allocation weight.

\section{Related Work}

\paragraph{Parent selection in test-time discovery.}
TTT-Discover uses a PUCT-based reuse rule \citep{yuksekgonul2026learning}. CCTS learns contrastive parent weights from a semantic concept hierarchy extracted from programs \citep{leleu2026ccts}, while ShinkaEvolve balances exploration and exploitation in parent sampling and rejects low-novelty proposals \citep{lange2025shinkaevolve}. SimpleTES excludes one-hop neighbors when selecting solutions for a shared prompt \citep{ye2026simpletes}. LC-DFT instead selects parents jointly and assigns each its own rollout bundle. Appendix~\ref{app:extended-related-work} discusses broader test-time learning and search approaches.

\paragraph{Batch Bayesian optimization.}
Batch Bayesian optimization models interactions among simultaneously evaluated points \citep{azimi2010batch}. Set-valued acquisitions optimize best-of-batch outcomes under a joint surrogate posterior; \citet{wilson2018maximizing} analyze their greedy construction and differentiable relaxations. Our current-frontier utility \(U_t(S;b_{t-1})\) and expected discovery gain \(\mathbb E[I_t(S)]\) have the batch probability-of-improvement and expected-improvement forms, respectively. In our setting, each selected parent receives a rollout bundle; observed bundle maxima inform reuse quality, and shared lineage guides allocation across parents. Maximizing the best observed outcome also connects our discovery objective to max-\(k\)-armed and extreme bandits \citep{cicirello2005max,carpentier2014extreme}.

\paragraph{Genealogical diversity and set-aware allocation.}
Search history informs both similarity and allocation: genealogical distance provides a domain-agnostic diversity measure \citep{gabor2017genealogical}, while Monte Carlo Elites uses offspring survival to allocate exploration among elites or archive cells \citep{sfikas2021montecarlo}. For joint selection, submodular objectives capture diminishing returns \citep{nemhauser1978analysis,krause2014submodular}; curriculum-guided hindsight experience replay combines modular proximity and submodular diversity under a scheduled tradeoff \citep{fang2019cher}. Our formulation starts from expected frontier improvement: at each threshold above the frontier, an additional parent contributes only if its bundle crosses the threshold and no selected bundle does. \LCDFT{} uses shared ancestry as a proxy for overlap among parents' threshold-hit events.

\section{Limitations}

DFT estimates reuse quality from each parent's historical bundles, using a state-value prior for untried parents. It measures quality relative to historical offspring rewards, which can favor consistently strong outcomes over rarer, larger frontier improvements. Model updates can also make earlier bundle outcomes less representative of current generation.

LC uses lineage rather than program content when selecting parents, so it can miss redundancy when distant branches converge on similar solutions. Its one-step objective does not explicitly account for the search opportunities that selected parents may create in later batches.

\section{Conclusion}

Test-time scientific discovery requires deciding which previously generated solutions to explore further. When exploration proceeds in large parallel batches, this becomes an allocation problem: a solution's contribution depends on which others are explored alongside it. We show that the one-step expected discovery gain is submodular, motivating joint selection beyond individual ranking. DFT uses past rollout bundles to assess which solutions warrant further exploration; LC uses shared lineage to decide which of them to explore together. Our program analysis links lower lineage overlap within a batch to more varied parent constructions and less semantic overlap among their offspring. A promising solution can be worth revisiting across steps even when exploring several similar solutions together adds little.

\subsection*{AI Use Statement}
We used generative AI tools for literature search, manuscript drafting and language editing, checking mathematical derivations and proofs, writing implementation code, and analyzing the semantics of generated programs. These tools also supported discussions of the method and experimental design. The authors take responsibility for the final manuscript, code, and reported results.

\subsection*{Reproducibility Statement}
Appendices~\ref{app:ablations}--\ref{app:mathematical-constructions} provide ablations, search analyses, and solution visualizations. Appendix~\ref{app:benchmark-contracts} specifies problem definitions, computational resources, training settings, run budgets, and evaluation protocols. Appendices~\ref{app:dft-details}--\ref{app:puct-baseline} give method details and proofs, and Appendix~\ref{app:prompt-example} provides a complete parent-conditioned prompt.

\ificlrfinal
\subsection*{Acknowledgments}
We thank Keqiang Yan, Xingyu Chen, and Xiyuan Wei for their helpful discussions.
\fi

\bibliography{ref}
\bibliographystyle{iclr2027_conference}

\clearpage
\appendix
\section{Ablation Studies}
\label{app:ablations}

We examine parent allocation, lineage weighting, singleton quality, and test-time training using Qwen3-8B, with \(K=8\) parents and \(n=64\) rollouts per parent. Tables~\ref{tab:allocation-ablations}--\ref{tab:training-ablation} report mean scores over three 50-step runs.

\subsection{Parent Allocation with DFT Scores}
\label{app:allocation-weight-ablation}

We hold the DFT estimator fixed and vary how the batch is selected (Table~\ref{tab:allocation-ablations}a). Standard DFT takes the top \(K\) parents (\(\lambda=0\)). Hard exclusion considers candidates in descending order of DFT score, skipping ancestors and descendants of parents already selected for the batch. Relative to standard DFT, hard exclusion yields a nearly identical mean bound on Erd\H{o}s and a higher mean score on AHC058. LC-DFT with fixed \(\lambda=0.5\) shows the same pattern. Of these four allocation rules, LC-DFT with the sigmoid schedule gives the best mean scores on both problems.

\subsection{Lineage Weighting}
\label{app:lineage-weighting-ablation}

We replace the harmonic weights in \Eqref{eq:lineage-features} with uniform weights, \(\phi_s(v)=1/|P^\star(s)|\) for \(v\in P^\star(s)\), keeping the DFT estimator and allocation schedule unchanged. Harmonic weights yield a higher mean score on AHC058 (Table~\ref{tab:allocation-ablations}b). On Erd\H{o}s, harmonic weights give more consistent bounds across the three runs (sample standard deviation \(5.82\times10^{-6}\) versus \(2.39\times10^{-5}\) for uniform weights). Uniform weights nevertheless give the lower mean bound, largely because repB reaches \(0.38088813\).

\begin{table}[H]
\centering
\caption{Parent allocation and lineage weighting with Qwen3-8B. Entries are mean scores over three 50-step runs. AHC058 scores are public-case means multiplied by 150.}
\label{tab:allocation-ablations}
\small
\setlength{\tabcolsep}{4pt}
\renewcommand{\arraystretch}{1.1}
\begin{tabular}{@{}lrrrr@{}}
\multicolumn{5}{c}{\textbf{(a) Parent allocation with DFT scores}} \\[3pt]
\toprule
 & \multicolumn{2}{c}{DFT} & \multicolumn{2}{c}{LC-DFT} \\
\cmidrule(lr){2-3}\cmidrule(lr){4-5}
Problem & Top \(K\) & Hard exclusion & Fixed \(\lambda=0.5\) & Sigmoid \\
\midrule
Erd\H{o}s \(\downarrow\) & 0.38094456 & 0.38094514 & 0.38094414 & \textbf{0.38092301} \\
AHC058 \(\uparrow\) & 758,789,165 & 761,103,411 & 762,268,014 & \textbf{766,321,006} \\
\bottomrule
\end{tabular}
\par\vspace{8pt}
\begin{tabular}{@{}lrr@{}}
\multicolumn{3}{c}{\textbf{(b) Lineage weighting}} \\[3pt]
\toprule
Problem & Uniform & Harmonic \\
\midrule
Erd\H{o}s \(\downarrow\) & \textbf{0.38091528} & 0.38092301 \\
AHC058 \(\uparrow\) & 757,049,539 & \textbf{766,321,006} \\
\bottomrule
\end{tabular}
\end{table}

\subsection{Singleton Quality}
\label{app:singleton-quality-ablation}

To evaluate LC beyond DFT, we use normalized PUCT scores as singleton quality while retaining the same LC allocator and sigmoid schedule. We instantiate LC-PUCT with rank and min-max normalization of the complete PUCT score from Appendix~\ref{app:puct-baseline} over the eligible buffer:
\[
\begin{aligned}
q_t^{\mathrm{rank}}(s)
&=\frac{|\mathcal H_t|-r_t(s)+1}{|\mathcal H_t|},\\
q_t^{\mathrm{minmax}}(s)
&=\frac{\operatorname{PUCT}_t(s)-\min_{u\in\mathcal H_t}\operatorname{PUCT}_t(u)}
{\max_{u\in\mathcal H_t}\operatorname{PUCT}_t(u)-\min_{u\in\mathcal H_t}\operatorname{PUCT}_t(u)}.
\end{aligned}
\]
Here \(r_t(s)\) is the parent's PUCT rank, with rank one assigned to the highest score. If all PUCT scores are equal, min-max normalization assigns quality one to every parent.

\begin{table}[H]
\centering
\caption{Singleton-quality ablation on Erd\H{o}s (lower is better). Entries are mean scores over three Qwen3-8B runs with 50 search steps.}
\label{tab:singleton-quality-ablation}
\small
\setlength{\tabcolsep}{4pt}
\renewcommand{\arraystretch}{1.1}
\begin{tabular}{@{}lr@{}}
\toprule
Method & Erd\H{o}s bound \(\downarrow\) \\
\midrule
PUCT & 0.38097148 \\
LC-PUCT (rank) & 0.38094334 \\
LC-PUCT (min-max) & 0.38093868 \\
\addlinespace
DFT & 0.38094456 \\
LC-DFT & \textbf{0.38092301} \\
\bottomrule
\end{tabular}
\end{table}

Both LC-PUCT variants improve the mean Erd\H{o}s bound over the PUCT baseline (Table~\ref{tab:singleton-quality-ablation}), demonstrating LC's use as a batch-allocation component with singleton quality scores other than DFT.

\subsection{Effect of Test-Time Training}
\label{app:training-ablation}

We compare LC-DFT with and without test-time training, keeping the quality estimator and allocation settings unchanged. Without model updates, the buffer and DFT scores still evolve from generated outcomes. At the same rollout budget, test-time training improves LC-DFT's mean performance on both problems (Table~\ref{tab:training-ablation}).

\begin{table}[H]
\centering
\caption{Effect of test-time training (TTT) on LC-DFT with Qwen3-8B. Entries are mean scores over three runs with 50 search steps. AHC058 scores are public-case means multiplied by 150.}
\label{tab:training-ablation}
\small
\setlength{\tabcolsep}{4pt}
\renewcommand{\arraystretch}{1.1}
\begin{tabular}{@{}llrr@{}}
\toprule
Method & TTT & Erd\H{o}s \(\downarrow\) & AHC058 \(\uparrow\) \\
\midrule
PUCT & Yes & 0.38097148 & 761,532,973 \\
LC-DFT & No & 0.38093988 & 761,634,453 \\
LC-DFT & Yes & \textbf{0.38092301} & \textbf{766,321,006} \\
\bottomrule
\end{tabular}
\end{table}

\section{How TriMul Kernels Improve During Search}
\label{app:trimul-kernel-search}

\begin{figure}[H]
    \centering
    \includegraphics[width=\linewidth]{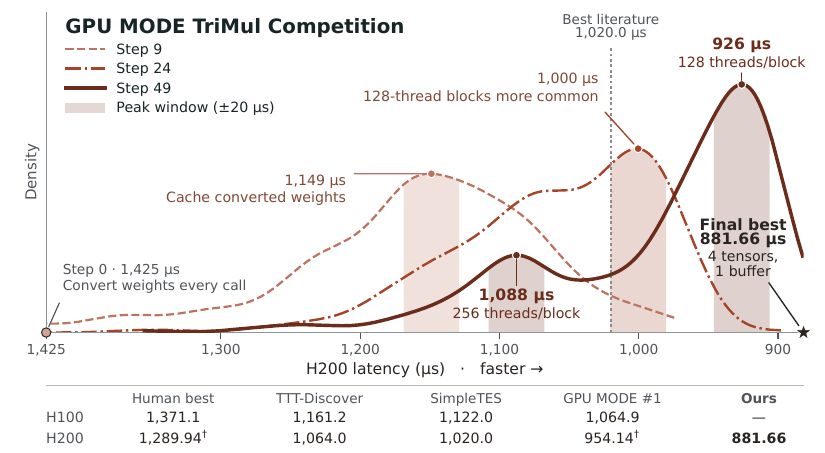}
    \caption{\textbf{TriMul kernel latency during Qwen3.8-27B LC-DFT search.}
    Latency is the geometric mean of the seven per-input mean runtimes on H200. We estimated each density with a Gaussian kernel of bandwidth \(20\,\mu\mathrm{s}\) using all valid programs at that step (311, 371, and 359 at steps 9, 24, and 49, respectively). Shading marks the \(\pm20\,\mu\mathrm{s}\) windows around the labeled peaks. The step-24 block-size annotation refers to the input of length 1,024 with 128 features. The axis runs from the faster step-0 program to the fastest program in the run (star, step 48).
    H100 references come from TTT-Discover, SimpleTES, and GPU MODE \citep{yuksekgonul2026learning,ye2026simpletes,gpumode_trimul_leaderboard}. \citet{ye2026simpletes} report the H200 timings for TTT-Discover and SimpleTES. For entries marked \(\dagger\), we reran the original H100 submissions on H200 and report the mean of three runs.}
    \label{fig:trimul-kernel-latencies}
\end{figure}

For each valid TriMul program at steps 0, 9, 24, and 49, we statically traced input preparation, triangular contraction, and output processing for the seven benchmark shapes (Figure~\ref{fig:trimul-kernel-latencies}). The most common design at steps 9, 24, and 49 fused input normalization, projection, and gating, used batched matrix multiplication for the contraction, and fused output normalization, gating, and projection. The faster of the two step-0 programs converted the projection and gate weights on every call. All 70 programs in the step-9 peak window cached prepared weights for reuse.

Even among programs that used the fused design on all seven shapes, the latency peak shifted from \(1{,}149\,\mu\mathrm{s}\) at step 9 to \(1{,}008\,\mu\mathrm{s}\) at step 24. Across all designs, the step-24 peak was at \(1{,}000\,\mu\mathrm{s}\). Of the 96 programs in that window, 75 used the fused design; the other 21 came from two of the eight selected parents and computed the input projection separately on at least one 384-feature input. Among fused programs near each step's overall peak, 128-thread output blocks became more common on the input of length 1,024 with 128 features: 8 of 70 programs used them at step 9, compared with 43 of 75 at step 24.

At step 49, 358 of 359 valid programs used the fused design. The two largest peaks in that step's latency distribution differed in their typical output block size. Near \(926\,\mu\mathrm{s}\), 106 of 126 programs used 128 threads per output block on all seven shapes. Near \(1{,}088\,\mu\mathrm{s}\), 28 of 39 used 256. The fastest program in the run (\(881.66\,\mu\mathrm{s}\), found at step 48) also used 128 threads per output block. It stored the two contraction operands, the output gate, and the matrix product in one buffer, a layout shared by 38 of the 126 programs near the faster peak.

\clearpage
\section{Per-Run Qwen3-8B Results}
\label{app:per-run-results}

\begin{table}[H]
\centering
\caption{Per-run Qwen3-8B results corresponding to Table~\ref{tab:main-results}. The final column reports mean \(\pm\) sample standard deviation. Each search uses 50 steps.}
\label{tab:per-run-results}
\footnotesize
\setlength{\tabcolsep}{1.8pt}
\renewcommand{\arraystretch}{1.1}
\begin{tabular}{@{}llrrrr@{}}
\toprule
Problem & Method & repA & repB & repC & Mean \(\pm\) Std \\
\midrule
\multirow{3}{*}{Erd\H{o}s \(\downarrow\)}
 & PUCT & 0.38094011 & 0.38102574 & 0.38094858 & \(0.38097148 \pm 0.00004718\) \\
 & DFT & 0.38095685 & 0.38094590 & 0.38093093 & \(0.38094456 \pm 0.00001301\) \\
 & LC-DFT & 0.38092972 & 0.38091949 & 0.38091981 & \(0.38092301 \pm 0.00000582\) \\
\addlinespace
\multirow{2}{*}{AC1 \(\downarrow\)}
 & DFT & 1.50499852 & 1.50439368 & 1.50526237 & \(1.50488485 \pm 0.00044536\) \\
 & LC-DFT & 1.50522885 & 1.50451389 & 1.50453094 & \(1.50475789 \pm 0.00040795\) \\
\addlinespace
\multirow{2}{*}{AC2 \(\uparrow\)}
 & DFT & 0.94555 & 0.94365 & 0.95176 & \(0.94699 \pm 0.00424\) \\
 & LC-DFT & 0.94960 & 0.94818 & 0.94877 & \(0.94885 \pm 0.00071\) \\
\addlinespace
\multirow{2}{*}{Circle 26 \(\uparrow\)}
 & DFT & 2.635977394754 & 2.634292402071 & 2.635983084917 & \(2.635417627248 \pm 9.74\times10^{-4}\) \\
 & LC-DFT & 2.635983084917 & 2.635983084917 & 2.635983084917 & \(2.635983084918 \pm 8.44\times10^{-15}\) \\
\addlinespace
\multirow{2}{*}{Circle 32 \(\uparrow\)}
 & DFT & 2.939572771206 & 2.939572771206 & 2.939572771206 & \(2.939572771206 \pm 1.26\times10^{-14}\) \\
 & LC-DFT & 2.939572771206 & 2.939572771206 & 2.939572771206 & \(2.939572771206 \pm 7.22\times10^{-15}\) \\
\addlinespace
\multirow{3}{*}{TriMul \(\downarrow\)}
 & PUCT & 7712.4 & 6550.6 & 5399.8 & \(6554.2 \pm 1156.3\) \\
 & DFT & 7904.4 & 3904.9 & 4291.7 & \(5367.0 \pm 2206.0\) \\
 & LC-DFT & 7638.8 & 4804.7 & 7559.9 & \(6667.8 \pm 1614.0\) \\
\addlinespace
\multirow{3}{*}{MLA \(\downarrow\)}
 & PUCT & 3585.9 & 3574.8 & 3469.9 & \(3543.5 \pm 64.0\) \\
 & DFT & 3503.5 & 3529.2 & 3541.6 & \(3524.8 \pm 19.4\) \\
 & LC-DFT & 3596.1 & 3613.2 & 3510.7 & \(3573.4 \pm 54.9\) \\
\addlinespace
\multirow{3}{*}{AHC058 \(\uparrow\)}
 & PUCT & 761,052,762 & 754,007,087 & 769,539,069 & \(761{,}532{,}973 \pm 7{,}777{,}118\) \\
 & DFT & 761,818,686 & 761,494,061 & 753,054,748 & \(758{,}789{,}165 \pm 4{,}968{,}803\) \\
 & LC-DFT & 765,285,895 & 759,991,103 & 773,686,021 & \(766{,}321{,}006 \pm 6{,}905{,}888\) \\
\addlinespace
\multirow{3}{*}{Pancreas \(\downarrow\)}
 & PUCT & 0.174730 & 0.177635 & 0.172385 & \(0.174916 \pm 0.002630\) \\
 & DFT & 0.178440 & 0.170829 & 0.177453 & \(0.175574 \pm 0.004139\) \\
 & LC-DFT & 0.172262 & 0.175919 & 0.172558 & \(0.173580 \pm 0.002031\) \\
\addlinespace
\multirow{3}{*}{PBMC \(\uparrow\)}
 & PUCT & 0.694786 & 0.690410 & 0.694902 & \(0.693366 \pm 0.002561\) \\
 & DFT & 0.701346 & 0.697643 & 0.691913 & \(0.696967 \pm 0.004753\) \\
 & LC-DFT & 0.696045 & 0.702832 & 0.696424 & \(0.698434 \pm 0.003814\) \\
\addlinespace
\multirow{3}{*}{Tabula \(\uparrow\)}
 & PUCT & 0.723612 & \textit{Timeout} & 0.723586 & \(0.723599 \pm 0.000019\) \\
 & DFT & 0.723592 & 0.728258 & \textit{Timeout} & \(0.725925 \pm 0.003300\) \\
 & LC-DFT & 0.726072 & 0.725314 & 0.723912 & \(0.725099 \pm 0.001096\) \\
\bottomrule
\end{tabular}
\par\smallskip
\parbox{\linewidth}{\footnotesize\raggedright
Statistics use unrounded values. Circle run values are verified 12-decimal lower bounds; means and standard deviations use the feasible radius sums from Appendix~\ref{app:circle-feasibility}. GPU latencies are in \(\mu\mathrm{s}\). AHC058 scores are public-case means multiplied by 150. Pancreas reports search MSE; PBMC and Tabula report held-out scores. Tabula statistics use completed evaluations.}
\end{table}

\section{Search-Tree Analysis}
\label{app:experimental-reporting}
\label{app:search-tree-metrics}

Table~\ref{tab:search-tree-summary} summarizes 69 Qwen3-8B runs across nine problems. Denoising statistics use the Pancreas search objective. Figure~\ref{fig:erdos-search-mechanism} shows the nine Erd\H{o}s runs: three repetitions each of PUCT, DFT, and LC-DFT. Each run has 50 steps and eight selected parents per step. These diagnostics use historical ancestry, including ancestors no longer in the selectable buffer.

\begin{table}[t]
\caption{Search-tree allocation and parent reuse for Qwen3-8B over three runs per problem and method. Overlap is the mean ancestor Jaccard overlap, with the range of run-level values in brackets. Reuse and successful reuse are equal-weight means of run-level percentages. Successful reuse is conditioned on selecting a previously selected parent; -- denotes no such selections.}
\label{tab:search-tree-summary}
\centering
\scriptsize
\setlength{\tabcolsep}{5pt}
\begin{tabular}{@{}llcrr@{}}
\toprule
Problem & Method & Ancestor overlap & Reuse (\%) & Successful reuse (\%) \\
\midrule
Erd\H{o}s & PUCT & 0.727 [0.720, 0.735] & 0.0 & -- \\
 & DFT & 0.807 [0.799, 0.816] & 37.6 & 5.62 \\
 & LC-DFT & 0.329 [0.316, 0.338] & 35.0 & 5.97 \\
\addlinespace
AC1 & DFT & 0.801 [0.784, 0.825] & 45.0 & 3.30 \\
 & LC-DFT & 0.313 [0.297, 0.323] & 44.2 & 2.35 \\
\addlinespace
AC2 & DFT & 0.806 [0.787, 0.818] & 45.7 & 2.43 \\
 & LC-DFT & 0.298 [0.270, 0.323] & 39.4 & 3.78 \\
\addlinespace
Circle 26 & DFT & 0.689 [0.644, 0.738] & 31.0 & 1.39 \\
 & LC-DFT & 0.308 [0.304, 0.311] & 48.3 & 2.67 \\
\addlinespace
Circle 32 & DFT & 0.726 [0.675, 0.759] & 51.0 & 2.02 \\
 & LC-DFT & 0.244 [0.176, 0.283] & 43.9 & 1.89 \\
\addlinespace
TriMul & PUCT & 0.656 [0.606, 0.697] & 2.9 & 0.00 \\
 & DFT & 0.734 [0.708, 0.766] & 47.1 & 5.70 \\
 & LC-DFT & 0.375 [0.366, 0.382] & 39.8 & 6.92 \\
\addlinespace
MLA & PUCT & 0.448 [0.350, 0.557] & 1.0 & 3.70 \\
 & DFT & 0.594 [0.533, 0.628] & 69.0 & 1.32 \\
 & LC-DFT & 0.231 [0.148, 0.331] & 57.6 & 1.75 \\
\addlinespace
AHC058 & PUCT & 0.643 [0.631, 0.650] & 0.0 & -- \\
 & DFT & 0.737 [0.699, 0.774] & 80.3 & 2.92 \\
 & LC-DFT & 0.254 [0.196, 0.309] & 52.0 & 3.36 \\
\addlinespace
Denoising (Pancreas) & PUCT & 0.647 [0.620, 0.668] & 0.0 & -- \\
 & DFT & 0.640 [0.411, 0.764] & 62.3 & 2.42 \\
 & LC-DFT & 0.222 [0.141, 0.307] & 53.0 & 2.33 \\
\bottomrule
\end{tabular}
\end{table}

\paragraph{Ancestor overlap.}
Let \(A(s)\) be the set of generated strict ancestors of parent \(s\), excluding \(s\) itself, initial seed states, and the abstract problem root. For two selected parents with known ancestry and a nonempty ancestor union, their Jaccard overlap is
\begin{equation}
\operatorname{Jac}(s,s')
=\frac{|A(s)\cap A(s')|}{|A(s)\cup A(s')|}.
\label{eq:ancestor-jaccard}
\end{equation}
For the selected parents \((s_{t,1},\ldots,s_{t,K_t})\), the per-step overlap is the arithmetic mean of \(\operatorname{Jac}(s_{t,i},s_{t,j})\) over valid pairs \(i<j\). Pairs with unknown ancestry or an empty union are excluded; overlap is undefined if no valid pairs remain. Lower overlap indicates that the selected parents share less generated ancestry. This is an unweighted structural diagnostic, distinct from the quality- and depth-weighted LC allocation objective in \Eqref{eq:lc-objective}.

\paragraph{Parent reuse.}
Let \(\mathcal U_{<t}=\bigcup_{u<t}\{s_{u,1},\ldots,s_{u,K_u}\}\) contain parents selected in earlier steps. The cross-step reuse fraction is
\begin{equation}
\operatorname{Reuse}_t
=\frac{1}{K_t}\sum_{i=1}^{K_t}
\mathbf 1\{s_{t,i}\in\mathcal U_{<t}\}.
\label{eq:parent-reuse-diagnostic}
\end{equation}
This statistic counts direct selections of the same parent state, rather than the descendant rollout attempts included in PUCT visit counts.

For both diagnostics, thin curves show individual runs and the method curve gives the equal-weight mean across the three repetitions at each step, using only defined values. Ancestor overlap measures where allocation concentrates in the genealogy; parent reuse measures repeated investment in exactly the same state.

\paragraph{Successful reuse.}
A reused selection is successful when its bundle contains a best offspring of that step and this offspring strictly improves the global best before the step. Each tied winning reused bundle counts once. The successful-reuse rate divides successful reused selections by all reused selections in the run. A run with no reused selections has no defined rate.

\paragraph{Run-level aggregation.}
For Table~\ref{tab:search-tree-summary}, ancestor overlap pools all valid within-step pairs in each run; the reuse fraction pools selected slots across steps. We then average each run-level statistic with equal weight across executions. The overlap intervals give the minimum and maximum run-level means, not confidence intervals.

\paragraph{Tree illustration.}
In Figure~\ref{fig:erdos-search-mechanism}, a tied best value retains the earlier representative. Dashed links connect successive best representatives and need not be parent--offspring edges; dotted links identify the final solution's ancestry. The step-34 breakthrough and step-43 parent reuse occur in the same C7-derived branch, which also yields the final solution.

\subsection{Offspring Semantics and Construction Groups}
\label{app:offspring-semantics}

Figure~\ref{fig:lineage-construction-diversity} analyzes all valid offspring at step 24 of the Qwen3-8B Erd\H{o}s repB searches: 278 DFT and 195 LC-DFT programs, generated from eight parents per method with 64 attempts each. The unit of analysis is an offspring program together with its supplied construction. This distinguishes programs that apply similar optimization procedures to different mathematical inputs.

\subsubsection{Semantic Classification}
\label{app:offspring-classification}

Program annotations were made with GPT-6-Astra assistance using shuffled source files and supplied constructions; method, parent, ancestry, and reward records were linked afterward. Annotations follow the active use of the supplied construction, constraints on the searched variables, and search operations that contribute to the returned solution. Source passages support the labels, and ambiguous cases were reviewed for consistent treatment. Table~\ref{tab:offspring-classification} defines the categories used in the figure and overlap statistic.

Inherited constructions are represented as piecewise-constant height profiles on \([0,1]\). We compare their integrated absolute difference, taking the smallest distance under reflection, complement, or both. Complete-link clustering at tolerance \(0.01\) requires every pair of profiles within a group to have distance at most \(0.01\). The resulting C1--C8 labels describe input shapes rather than parent identities or vector lengths. Different parents can therefore belong to the same group.

Each program contributes one count. A program that searches both its inherited construction and independent starts retains the inherited shape group and is additionally counted as mixed-start. A program that searches independent starts and uses the inherited construction only as a fallback or comparison belongs to Fresh. Four unresolved conditional uses remain in Conditional. The figure combines starting-construction groups with the three displayed constraint categories and seven search strategies; finer annotations distinguish input transformations and initialization types.

\begin{table}[t]
\centering
\caption{Semantic categories for the Erd\H{o}s offspring programs in Figure~\ref{fig:lineage-construction-diversity}.}
\label{tab:offspring-classification}
\small
\setlength{\tabcolsep}{4pt}
\renewcommand{\arraystretch}{1.12}
\begin{tabular}{@{}p{0.20\linewidth}p{0.75\linewidth}@{}}
\toprule
Category & Classification rule \\
\midrule
\multicolumn{2}{@{}l}{\textit{Starting construction (Start)}} \\
C1--C8 & Searches the inherited shape or its transformations, either alone or together with independent starts. \\
Fresh & Searches independent starts; the inherited shape is unused or serves only as a comparison or fallback. \\
Conditional & Source and supplied input do not resolve the inherited shape's role in the search. \\
\midrule
\multicolumn{2}{@{}l}{\textit{Variable constraints (Space)}} \\
Free & Heights are independently parameterized, with problem-specific bounds or mass constraints. \\
Mirror & Reflected coordinates are tied by mirror symmetry. \\
Custom & Uses a different constrained parameterization. \\
\midrule
\multicolumn{2}{@{}l}{\textit{Search strategy (Search)}} \\
Local & Locally refines a single starting construction. \\
Multi-start & Locally refines several starting constructions. \\
Adaptive & Perturbs and refines an incumbent, updating the search center as improvements are found. \\
Population & Searches a population through selection and variation. \\
Stochastic & Explores through stochastic moves and an acceptance rule. \\
Hybrid & Combines distinct search procedures whose outcomes contribute to the returned solution. \\
Direct & Constructs or selects a candidate without iterative optimization. \\
\bottomrule
\end{tabular}
\end{table}

\subsubsection{Overlapping Coefficient and Sensitivity}
\label{app:offspring-overlap}

For each parent, we divide counts in the joint starting-construction--constraint--strategy categories by its number of valid offspring. For two parents with proportions \(p_g\) and \(p'_g\), the overlapping coefficient \citep{inman1989overlapping} is \(\sum_g\min(p_g,p'_g)\): zero denotes disjoint category distributions and one denotes identical proportions. We average this quantity over the 28 pairs of parents within each method's batch. These are the same category combinations shown in Figure~\ref{fig:lineage-construction-diversity}(b).

Table~\ref{tab:offspring-content-summary} summarizes the counts and mean overlapping coefficients. The inherited constructions searched by these programs form one group under DFT and seven under LC-DFT. Merging the starting-construction groups leaves nearly identical overlapping coefficients for variable constraints and search strategies. Thus, in this Erd\H{o}s batch, the separation primarily reflects different constructions being searched, rather than different optimization strategies alone.

\begin{table}[t]
\centering
\caption{Offspring semantics at step 24 of Erd\H{o}s repB. The four program categories partition valid offspring; mixed-start searches include population searches seeded with the inherited construction. Lower overlapping coefficients indicate more distinct offspring distributions over semantic groups across parents.}
\label{tab:offspring-content-summary}
\small
\setlength{\tabcolsep}{6pt}
\begin{tabular}{@{}lrr@{}}
\toprule
Statistic & DFT & LC-DFT \\
\midrule
Rollout attempts & 512 & 512 \\
Valid offspring programs & 278 & 195 \\
\quad Inherited-construction search only & 37 & 3 \\
\quad Mixed inherited and independent search & 166 & 118 \\
\quad Independent search & 72 & 73 \\
\quad Conditional use & 3 & 1 \\
Groups of inherited constructions & 1 & 7 \\
\midrule
Overlapping coefficient (construction--constraint--strategy) & 0.301 & 0.158 \\
Overlapping coefficient (constraint--strategy) & 0.346 & 0.347 \\
\bottomrule
\end{tabular}
\end{table}

Changing the shape tolerance from \(0.01\) to \(0.005\) leaves DFT at one group and increases LC-DFT from seven to eight; the mean overlapping coefficients are then \(0.301\) and \(0.157\). At tolerance \(0.02\), the group counts and coefficients match those at \(0.01\). The observed separation is therefore stable across these grouping resolutions.

\subsubsection{Score Distributions and Subsequent Progress}
\label{app:offspring-content-progress}

Figure~\ref{fig:lineage-construction-diversity}(c) groups scores by the starting-construction category of the evaluated program. Group density contributions use a common bandwidth and each method's total valid-offspring count, and are displayed over their observed score ranges. The displayed bound range contains 198 of the 278 DFT scores and 143 of the 195 LC-DFT scores; density normalization uses all valid scores. Free-height searches involving DFT's shared construction account for \(95.9\%\) of the density at its main peak, while LC-DFT's construction groups contribute to different score regions. The dashed PUCT curve gives a matched-step score reference.

The C7-derived branch connects this semantic analysis to the later progress in Figures~\ref{fig:lineage-construction-diversity}(d) and~\ref{fig:erdos-search-mechanism}. At step 34, its selected parent produces all three offspring that improve the previous frontier, among 64 attempts; the other seven bundles produce none in 448 attempts. Descendants of this parent retain 100 free heights through steps 36--39, varying multistart initializations and local refinement. At step 41, each inherited segment is divided into two equal segments with the same initial height, preserving the starting shape while allowing 200 heights to be optimized independently.

The resulting parent is selected at both steps 42 and 43. Its first bundle improves the parent without advancing the frontier. The best offspring program at step 42 combines inherited, complementary, and random initializations, then perturbs the best solution found. At step 43, the new program starts directly from the inherited construction and increases the perturbation scale from \(0.001\) to \(0.01\), using the latest local-search result as the next perturbation center. This second reuse lowers the global bound by \(1.48\times10^{-5}\). The same lineage yields the final best construction at step 48, with bound \(0.38091948873884124\); its program refines 200 inherited free heights using SLSQP and local perturbations.

\subsection{Offspring Quality and Final Discoveries}
\label{app:offspring-quality}

Table~\ref{tab:offspring-quality} compares offspring validity, bundle quality, and final discoveries. The rate statistics cover all 50 steps of three DFT and three LC-DFT runs per problem, totaling 54 runs across nine problems. Validity is the fraction of all \(25{,}600\) attempts in a run that pass the problem verifier and receive a finite score.

For each problem, we set a common quality threshold to the median of the finite bundle-best scores pooled across both methods and all six runs. A bundle's score is the best score among its valid offspring. The median-threshold bundle rate is the fraction of all 400 bundles in a run whose best score is at least as good as this threshold, following the problem's metric direction. Bundles without valid offspring remain in the denominator and do not meet the threshold.

Each rate is computed per run and then averaged across three runs. The table reports LC-DFT minus DFT in percentage points. Score comparisons use the mean scores and displayed precision of Table~\ref{tab:main-results}; denoising uses Pancreas search MSE.

\begin{table}[tbp]
\centering
\caption{Offspring quality and final discoveries with Qwen3-8B. Rate differences are LC-DFT minus DFT, in percentage points (pp).}
\label{tab:offspring-quality}
\small
\setlength{\tabcolsep}{5pt}
\renewcommand{\arraystretch}{1.1}
\begin{tabular}{@{}lrrc@{}}
\toprule
Problem & \shortstack{Valid rate\\(pp)} & \shortstack{Median-threshold\\bundle rate (pp)} & \shortstack{Score\\vs.\ DFT} \\
\midrule
Erd\H{o}s & $-9.75$ & $-23.83$ & \(\checkmark\) \\
AC1 & $+3.22$ & $-33.83$ & \(\checkmark\) \\
AC2 & $-16.03$ & $-15.00$ & \(\checkmark\) \\
Circle 26 & $-3.25$ & $-5.00$ & \(\checkmark\) \\
Circle 32 & $-0.58$ & $-3.17$ & \(=\) \\
TriMul & $-5.14$ & $-22.17$ & \(\times\) \\
MLA & $-8.47$ & $-26.67$ & \(\times\) \\
AHC058 & $+0.17$ & $-23.17$ & \(\checkmark\) \\
Denoising (Pancreas) & $-14.02$ & $-23.58$ & \(\checkmark\) \\
\bottomrule
\end{tabular}
\par\smallskip
\parbox{\linewidth}{\footnotesize\raggedright
\(\checkmark\), \(=\), and \(\times\) indicate better, tied, and worse mean scores, respectively.}
\end{table}

On TriMul and MLA, LC-DFT has lower valid-offspring and median-threshold bundle rates than DFT, together with higher mean latency. Broader exploration needs enough successful generations to develop alternative directions into fast kernels; the lower yields suggest that too few such refinements are obtained within the 8B search budget.

\section{Best-So-Far Search Trajectories}
\label{app:search-trajectories}

\begin{figure}[!htbp]
    \centering
    \includegraphics[width=\linewidth]{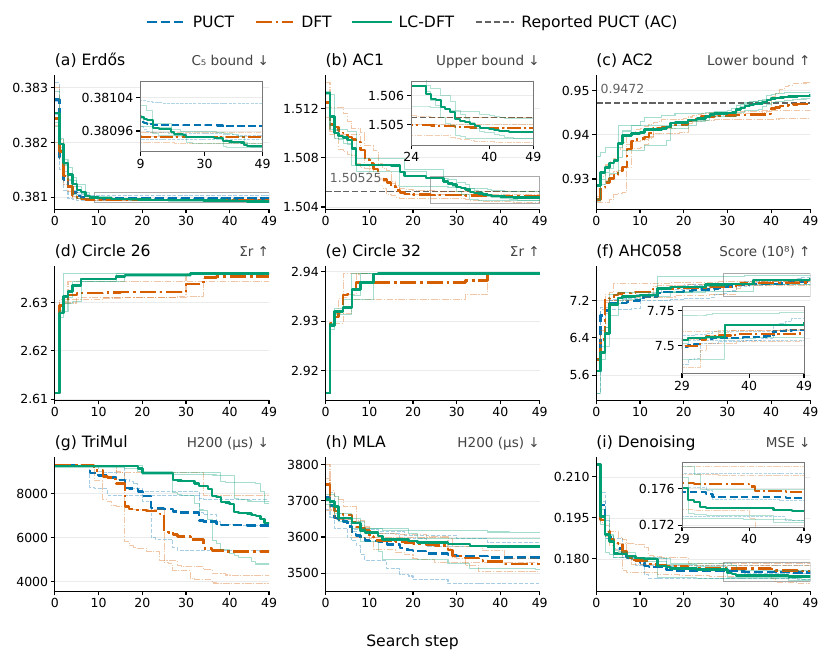}
    \caption{\textbf{Best-so-far search trajectories.}
    Thin lines show individual runs; thick lines show their pointwise means.
    Insets show final-stage detail.
    Gray dashed lines in AC1/AC2 show the PUCT best values reported by TTT-Discover.
    Circle curves show recorded verifier scores before the precision repairs used in Table~\ref{tab:main-results}.
    AHC058 reports public-case means multiplied by 150, with the axis in units of \(10^8\).
    TriMul and MLA report H200 latency in microseconds; denoising shows the online Pancreas MSE.}
    \label{fig:best-so-far-trajectories}
\end{figure}

Figure~\ref{fig:best-so-far-trajectories} shows progress over the search budget for the Qwen3-8B comparisons in Table~\ref{tab:main-results}.

\section{Mathematical Constructions}
\label{app:mathematical-constructions}

\begin{figure}[!htbp]
    \centering
    \includegraphics[width=\linewidth]{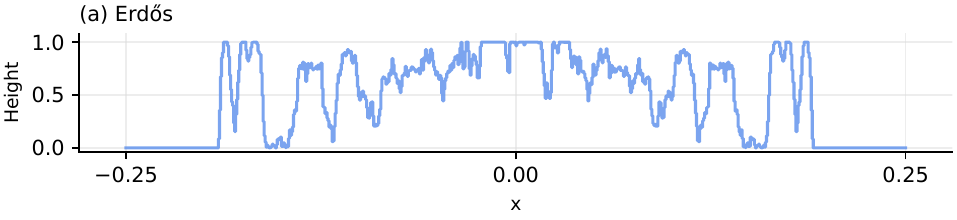}
    \par\smallskip
    \includegraphics[width=\linewidth]{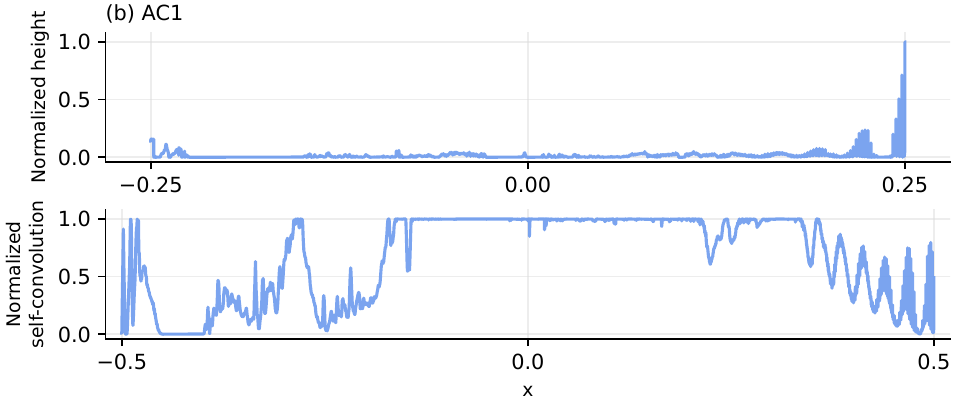}
    \caption{\textbf{Erd\H{o}s and AC1 constructions found by LC-DFT with Qwen3.8-27B.}
    (a) The Erd\H{o}s construction, shown as its piecewise-constant height function.
    (b) The AC1 height function and its discrete self-convolution.
    The AC1 height and self-convolution curves are independently normalized to $[0,1]$ for display.}
    \label{fig:27b-height-constructions}
\end{figure}

\begin{figure}[!htbp]
    \centering
    \includegraphics[width=\linewidth]{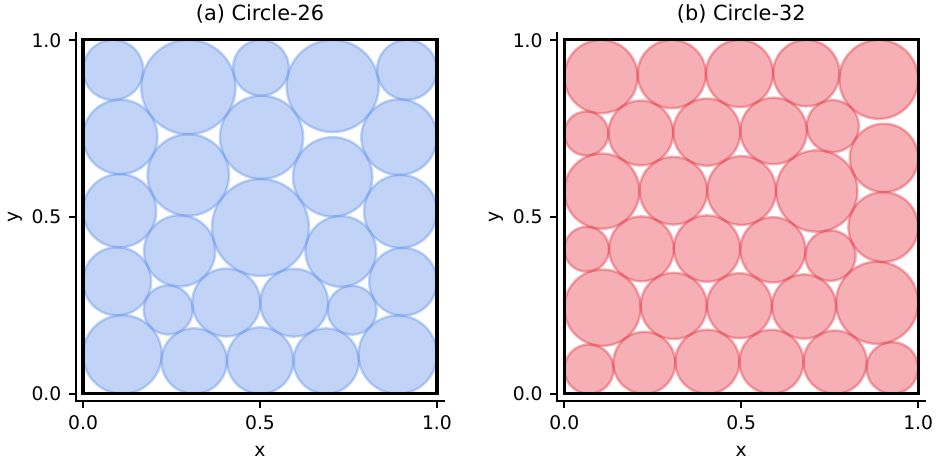}
    \caption{\textbf{Circle-packing constructions found by LC-DFT with Qwen3.8-27B.}
    (a) Circle-26 and (b) Circle-32, with sum-of-radii lower bounds of $2.635983084917$ and $2.939572771206$, respectively.
    Both panels show the unit square at the same scale, using the verified constructions described in Appendix~\ref{app:circle-feasibility}.}
    \label{fig:27b-circle-constructions}
\end{figure}

Figures~\ref{fig:27b-height-constructions} and~\ref{fig:27b-circle-constructions} visualize the Erd\H{o}s, AC1, and circle-packing constructions found by \LCDFT{} with Qwen3.8-27B and reported in Table~\ref{tab:best-known-results}.

\section{Problems and Experimental Settings}
\label{app:benchmark-contracts}

\subsection{Problem Definitions}
\label{app:task-definitions}

\begin{table}[t]
\caption{Problem objectives and evaluation procedures, following TTT-Discover \citep{yuksekgonul2026learning}.}
\label{tab:task-contracts}
\centering
\scriptsize
\setlength{\tabcolsep}{3.5pt}
\begin{tabular}{@{}p{0.19\linewidth}p{0.76\linewidth}@{}}
\toprule
Problem & Evaluation \\
\midrule
Erd\H{o}s & Recompute the normalized step-function cross-correlation bound from the emitted certificate; minimize the verified bound. \\
AC1 / AC2 & Validate the emitted nonnegative step sequence and deterministically recompute the AC1 upper-bound or AC2 lower-bound certificate. \\
Circle 26 / 32 & Recompute the sum of radii after unit-square boundary and pairwise non-overlap checks at \(10^{-12}\) tolerance. \\
TriMul / MLA & GPU Mode benchmarks on one H200 with reference correctness checks. TriMul reports the geometric mean of seven case means. MLA reports the arithmetic mean at prefill length \(6144\), using \(4096\) only for warm-up. Table~\ref{tab:gpu-contracts} gives input shapes, numerical tolerances, and timing rules. \\
AHC039 / AHC058 & Official testers on 150 public inputs; the search score is the mean absolute score across cases. \\
Denoising & OpenProblems v1.0.0 split with seed 42. Minimize Pancreas MSE subject to \(0.97\le(0.257575-p)/(0.257575-0.031739)\le1\), where \(p\) is the Poisson metric. Evaluate the lowest-MSE valid program on held-out PBMC and Tabula Muris Senis Lung data. The reported OpenProblems score is the mean of the MSE and Poisson scores, each linearly normalized to 0 for no denoising and 1 for perfect reconstruction using that test dataset's reference values, without clipping. \\
\bottomrule
\end{tabular}
\end{table}

\begin{table*}[t]
\caption{Kernel evaluation on H200. Correctness is checked against the reference implementation before timing. TriMul reports the geometric mean of seven per-case arithmetic means; MLA reports the arithmetic mean for the single timed case at prefill length \(6144\). Here \(B\), \(N\), and \(C\) denote TriMul batch, sequence, and channel dimensions; \(h=128\) throughout.}
\label{tab:gpu-contracts}
\centering
\scriptsize
\setlength{\tabcolsep}{2pt}
\begin{tabular}{@{}p{0.08\linewidth}p{0.12\linewidth}p{0.39\linewidth}p{0.17\linewidth}p{0.18\linewidth}@{}}
\toprule
Problem & Numeric type & Timed benchmark cases & Correctness & Timing rule \\
\midrule
TriMul & FP32 inputs, masks, and weights & \((B,N,C;\text{mask},\text{distribution})\): \((2,256,128;\mathrm{no},\mathcal N)\), \((1,768,128;\mathrm{no},\mathrm{Cauchy})\), \((2,256,384;\mathrm{yes},\mathcal N)\), \((1,512,128;\mathrm{no},\mathcal N)\), \((1,1024,128;\mathrm{no},\mathrm{Cauchy})\), \((1,768,384;\mathrm{yes},\mathcal N)\), \((1,1024,384;\mathrm{no},\mathcal N)\) & 18-case test suite and per-benchmark check; \(\mathrm{rtol}=2\times10^{-2}\), \(\mathrm{atol}=2\times10^{-2}\) & Suite warm-up; 3--100 repeats per case; stop at SEM/mean \(<10^{-3}\), 10 s accumulated measured time, or 120 s wall time \\
MLA Decode & BF16 inputs, cache, and weights & \((B,\text{prefill},\text{dim},d_q)=(128,6144,7168,1536)\); prefill \(4096\) is warm-up only. Decode length 1, 128 heads, 128-value and 64-RoPE dimensions & 4-case test suite; timed-case check before timing and after each repeat; \(\mathrm{rtol}=2\times10^{-2}\), \(\mathrm{atol}=8\times10^{-3}\) & 0.2 s warm-up; 3--100 repeats; stop at SEM/mean \(<10^{-2}\) or 30 s accumulated measured time \\
\bottomrule
\end{tabular}
\end{table*}

\begin{table}[t]
\caption{State values \(V\) and offspring rewards \(R\), both oriented so that larger is better. Here \(r\) is the native verifier score and \(\bar s\) is the mean absolute score over public AHC inputs. The mappings preserve the problem's ordering but can differ in scale.}
\label{tab:reward-contracts}
\centering
\scriptsize
\setlength{\tabcolsep}{3pt}
\begin{tabular}{@{}p{0.21\linewidth}p{0.20\linewidth}p{0.31\linewidth}p{0.19\linewidth}@{}}
\toprule
Problem & Native objective & State value \(V\) & Offspring reward \(R\) \\
\midrule
Erd\H{o}s / AC1 & minimize bound \(r\) & \(-r\) & \(1/(10^{-8}+r)\) \\
AC2 & maximize bound \(r\) & \(r\) & \(r\) \\
Circle 26 / 32 & maximize radii sum \(r\) & \(r\) & \(r\) \\
TriMul & minimize runtime \(r\) & \(-r\) & \(1500/r\) \\
MLA Decode & minimize runtime \(r\) & \(-r\) & \(5000/r\) \\
AHC039 & maximize mean score \(\bar s\) & \(\bar s\) for accepted states & \(\bar s/1500\) \\
AHC058 & maximize mean score \(\bar s\) & \(\bar s\) for accepted states & \(\bar s/(1500\cdot2000)\) \\
Denoising & minimize Pancreas MSE \(r\) & \(-r\) & \(1/r\), \(r>0\) \\
\bottomrule
\end{tabular}
\vspace{2pt}

\parbox{\linewidth}{\scriptsize Invalid programs do not become selectable states. Their failed attempts count toward the bundle budget but contribute no reward to the DFT reference distribution. Appendix~\ref{app:dft-details} specifies the history rules.}
\end{table}

\subsection{Training and Computational Resources}
\label{app:compute-resources}

Our computational setup uses one node with eight NVIDIA H200 GPUs and 224 CPUs for generation and training with either Qwen3-8B or Qwen3.8-27B. AC1 and AC2, Erd\H{o}s, and 27B circle packing use additional CPU evaluation nodes with \(256\,\mathrm{GiB}\) of memory each. GPU-kernel evaluation uses one H200 per candidate.

Test-time updates use LoRA rank \(32\), scale \(16\), and zero dropout on the attention projections and feed-forward linear layers. Weight decay is zero, and the Adam coefficients are \((0.9,0.95)\). In the main experiments, one model update follows each completed selection batch. Both models use the problem-specific learning rates and KL coefficients in Table~\ref{tab:experiment-settings}, which also lists the Qwen3-8B generation budgets. Table~\ref{tab:27b-model-settings} gives the Qwen3.8-27B generation and sampling settings and its additional LoRA targets. The AHC learning rates and KL coefficients follow the released problem configurations.

Within each problem, the main method comparisons use the same search and training pipeline, including buffer management, training settings, and the problem evaluator.

\subsection{Search Budgets and Repeated Runs}
\label{app:run-budgets}

The main experiments with both models use 50 steps, selecting \(K=8\) parents with \(n=64\) attempts each, for \(25{,}600\) attempts per run. Tables~\ref{tab:experiment-settings} and~\ref{tab:27b-model-settings} give the generation limits, shared by our methods within each model and problem.

\begin{table*}[t]
\caption{Problem-specific experimental settings for Qwen3-8B. Length limits are measured in tokens.}
\label{tab:experiment-settings}
\centering
\scriptsize
\setlength{\tabcolsep}{4pt}
\begin{tabular}{@{}lrrrrrrr@{}}
\toprule
Problem & Steps & Attempts & \shortstack{Context\\limit} & \shortstack{Prompt +\\thinking limit} & \shortstack{Response\\limit} & Learning rate & KL coefficient \\
\midrule
Erd\H{o}s' minimum overlap & 50 & 25,600 & 32,768 & 26,000 & 32,768 & $4\times10^{-5}$ & 0.10 \\
Autocorrelation inequality (AC1) & 50 & 25,600 & 32,768 & 26,000 & 32,768 & $4\times10^{-5}$ & 0.10 \\
Autocorrelation inequality (AC2) & 50 & 25,600 & 32,768 & 26,000 & 32,768 & $4\times10^{-5}$ & 0.10 \\
Circle packing ($n=26$) & 50 & 25,600 & 32,768 & 26,000 & 32,768 & $4\times10^{-5}$ & 0.10 \\
Circle packing ($n=32$) & 50 & 25,600 & 32,768 & 26,000 & 32,768 & $4\times10^{-5}$ & 0.10 \\
TriMul & 50 & 25,600 & 32,768 & 26,000 & 32,768 & $4\times10^{-5}$ & 0.10 \\
MLA Decode & 50 & 25,600 & 32,768 & 26,000 & 32,768 & $4\times10^{-5}$ & 0.10 \\
AHC039 (Geometry) & 50 & 25,600 & 32,768 & 22,000 & 32,768 & $4\times10^{-5}$ & 0.01 \\
AHC058 (Scheduling) & 50 & 25,600 & 32,768 & 25,000 & 32,768 & $2\times10^{-5}$ & 0.01 \\
Denoising (Pancreas) & 50 & 25,600 & 32,768 & 26,000 & 32,768 & $4\times10^{-5}$ & 0.10 \\
\bottomrule
\end{tabular}
\vspace{2pt}

\parbox{0.98\linewidth}{\scriptsize Each step uses $K=8$ parents and $n=64$ rollouts per parent, for 512 attempts. Context limits include the prompt and response; response limits include generated thinking and code. The prompt-plus-thinking limit reserves context for code completion.}
\end{table*}

\begin{table}[t]
\caption{Qwen3.8-27B settings shared across problems. Length limits are measured in tokens.}
\label{tab:27b-model-settings}
\centering
\small
\begin{tabular}{@{}ll@{}}
\toprule
Setting & Value \\
\midrule
Context and response limits & 65,536 each \\
Prompt + thinking limit & 40,000 \\
Temperature & 1.0 \\
Top-$p$ & 0.95 \\
Top-$k$ & 20 \\
Additional LoRA targets & \shortstack[l]{Linear-attention input\\and output projections} \\
\bottomrule
\end{tabular}
\end{table}

\paragraph{Buffer management.}
Direct DFT and LC-DFT both consider every selectable state in the buffer. The buffer retains at most the two highest-value offspring of each direct parent, subject to an overall capacity of 1000 states. Historical bundle evidence and ancestor paths are retained separately when states leave the selectable buffer. LC-DFT applies Algorithm~\ref{alg:lc-allocation} to their DFT scores.

\paragraph{Repeated runs.}
Our Qwen3-8B results in Table~\ref{tab:main-results} average verifier scores over three complete runs per problem and method. Circle scores undergo feasibility repair before aggregation (Appendix~\ref{app:circle-feasibility}); denoising evaluates each run's selected program on held-out data (Appendix~\ref{app:denoising-evaluation}). Qwen3.8-27B uses one complete run per problem and reports its best verified solution, with the selection scope given in Appendix~\ref{app:best-result-reporting}.

Under the reported search and generation budgets, Qwen3-8B did not produce improvements on AHC039. We therefore include AHC039 only in the Qwen3.8-27B evaluation.

\paragraph{Published and reproduced baselines.}
Starred baseline cells in Table~\ref{tab:main-results} use our three-run PUCT means. For AC1, AC2, Circle 26, and Circle 32, we compare the mean of our three LC-DFT runs, rather than the best of the three, with TTT-Discover's Qwen3-8B results. For AC1 and AC2, we use the bounds reported by \citet[Table~2]{yuksekgonul2026learning}; for circle packing, we use verified bounds from the released programs (Appendix~\ref{app:circle-feasibility}). On AC1 and AC2, every LC-DFT run improves on the corresponding published bound (Table~\ref{tab:per-run-results}).

The original Qwen3-8B Erd\H{o}s value, \(0.380932\), is a program-reported bound accepted under the released tolerance check; our values are recomputed C5 verifier scores. All reported Qwen3-8B circle-packing runs use the same CPU evaluation settings.

The Qwen3-8B AHC058 scores in Table~\ref{tab:main-results} are public-case means multiplied by \(150\).

\subsection{Evaluation Protocols}
\label{app:evaluation-protocols}

Kernel evaluation uses one H200, with numerical checks and timing procedures given in Table~\ref{tab:gpu-contracts}. AHC search evaluates programs on 150 public inputs using the official tester. Denoising uses OpenProblems v1.0.0 data, the released Poisson constraint, and strictly positive finite MSE values; Table~\ref{tab:task-contracts} specifies the data split and score.

\subsubsection{MLA Reference Evaluation on H200}
\label{app:mla-h200-retest}
We evaluate the three released TTT-Discover MLA programs without modifying their source code and use the lowest runtime in the \emph{Best literature} column of Table~\ref{tab:best-known-results}. Although TTT-Discover reports its final MLA results on MI300X, its search obtains correctness and runtime rewards on H200 \citep[Section~4.2 and Appendix~C.1]{yuksekgonul2026learning}. We compare the released programs and our own using the same H200 evaluation protocol in Table~\ref{tab:gpu-contracts}.

All three programs pass the correctness checks; their runtimes are reported in Table~\ref{tab:mla-h200-retest}. Measurements use one H200 with PyTorch 2.13.0+cu129, CUDA 12.9, and Triton 3.7.1. The timed interval includes the complete program call and final GPU synchronization, excluding input generation, reference checks, and initial compilation. The lowest mean, \(1876.903\,\mu\mathrm{s}\), is rounded to \(1876.9\,\mu\mathrm{s}\) in the main table.

\begin{table}[t]
\centering
\caption{Mean H200 runtimes of the three released TTT-Discover MLA programs, evaluated without source modifications under our protocol.}
\label{tab:mla-h200-retest}
\small
\begin{tabular}{@{}lrc@{}}
\toprule
Released program & Runtime ($\mu$s) $\downarrow$ & Correctness \\
\midrule
\texttt{mla\_code\_1.py} & 2976.789 & Pass \\
\texttt{mla\_code\_2.py} & \textbf{1876.903} & Pass \\
\texttt{mla\_code\_3.py} & 1901.617 & Pass \\
\bottomrule
\end{tabular}
\end{table}

The leading submission on the AMD MI300X MLA leaderboard \citep{gpumode_mla_leaderboard} uses an AMD-specific HIP implementation.

\subsubsection{Circle-Packing Feasibility Repair}
\label{app:circle-feasibility}
The online verifier uses a geometric tolerance of \(10^{-14}\) in our reported 8B and 27B circle-packing runs. For each best solution from our experiments, selected by its original score, we keep the centers fixed and reduce each radius by the maximum of zero, its boundary violation, and half its largest incident overlap. Reductions are computed at high precision and rounded upward to multiples of \(10^{-30}\); the resulting constructions are then verified using exact rational inequalities. The DFT and LC-DFT means in Table~\ref{tab:main-results} average the full exact repaired sums before rounding to the nearest value at 12 decimal places. Individual 8B run values and the 27B results in Table~\ref{tab:best-known-results} are instead rounded downward to 12-decimal lower bounds. For the saved 27B constructions, the repair tool admits input violations up to \(1.01\times10^{-14}\); the repaired outputs pass exact zero-tolerance checks. For Circle 32, the exactly verified construction has radius sum \(2.939572771206302698675339802407\), yielding the certified 12-decimal lower bound \(2.939572771206\). This postprocessing does not change the online rewards or search trajectories.

For the TTT-Discover Circle baselines, we rerun the released Appendix B.1 programs with Python 3.12.14, NumPy 1.26.4, SciPy 1.17.1, and one BLAS/OpenMP thread. Repairing the Circle 26 program output gives the exact radius sum \(2.635983084917577910359821862632\). For Circle 32, the program's validation check rejects its optimized construction and returns an invalid initial layout. We use the saved optimized construction before this fallback; repairing it gives the exact feasible sum \(2.939572771200151186664887039303\). The repair procedure admits input violations up to \(10^{-12}\) and \(1.024\times10^{-12}\), respectively; both outputs pass exact zero-tolerance checks without further optimization. Rounding these sums downward gives the 12-decimal lower bounds \(2.635983084917\) and \(2.939572771200\). Programs, saved outputs, and certificates are archived under \path{results/reference_checks/ttt_discover_circle_precision_20260923/}.

\subsubsection{Denoising Search and Held-Out Evaluation}
\label{app:denoising-evaluation}
For each Qwen3-8B run, the program with the lowest valid Pancreas MSE is evaluated on held-out PBMC and Tabula. All nine programs complete PBMC evaluation. On Tabula, all three LC-DFT programs complete, while one DFT and one PUCT program reach the per-dataset \(1200\)-second limit. Table~\ref{tab:main-results} averages completed evaluations and displays their counts.

The two programs that time out use high-dimensional PCA embeddings (1500 dimensions for DFT and 1000 for PUCT), followed by 25 and 20 graph-diffusion steps over all genes, respectively. Tabula contains 24,540 cells, compared with 1087 for PBMC, substantially increasing the cost of nearest-neighbor construction and repeated diffusion.

\subsection{27B Results and Selection Scope}
\label{app:best-result-reporting}
For Table~\ref{tab:best-known-results}, selection covers all verified candidates generated during each Qwen3.8-27B run, using the budgets in Appendix~\ref{app:run-budgets} and model settings in Table~\ref{tab:27b-model-settings}.

The two AHC values are AtCoder submission totals for the unchanged programs selected by public-test performance. Held-out denoising evaluates the unchanged program selected by Pancreas MSE on frozen PBMC and Tabula splits. Its OpenProblems-aligned scores are \(0.7120044653\) and \(0.7368941522\), displayed at the references' two-decimal precision in Table~\ref{tab:best-known-results}.

\subsection{Literature Results and Best-Known Records}
\label{app:external-result-references}
Table~\ref{tab:best-known-results} presents the best literature results for each problem alongside best-known records; Tables~\ref{tab:published-math-results} and~\ref{tab:published-application-results} retain the broader method comparisons. TTT-Discover entries in the \emph{Best literature} column use gpt-oss-120B, including the released MLA programs. SimpleTES also uses gpt-oss-120B and supplies the Erd\H{o}s bound \(0.380868\), AC2 bound \(0.962694\), and Circle 26 and Circle 32 values \(2.635983\) and \(2.939572\) \citep[Table 1 and Supplementary Tables 17--18]{ye2026simpletes}. The Circle entries retain the paper's six-decimal precision. SimpleTES uses a default budget of \(32\times100\times16=51{,}200\) evaluator queries, twice our \(25{,}600\) attempts. Table~\ref{tab:published-math-results} retains the TTT-Discover Erd\H{o}s value \(0.380876\) as a program-reported estimate, not as a recomputed C5 verifier score. These published results retain their original search budgets and initialization choices.

The best-known column retains source records checked on September 22, 2026, with the AHC and GPU leaderboard records updated on September 25. The EinsteinArena leaderboards supply \(0.38085857\) for Erd\H{o}s~\citep{einsteinarena_erdos}, \(1.50274365\) for AC1~\citep{einsteinarena_ac1}, and \(0.96359\) for AC2~\citep{einsteinarena_ac2}. Circle-packing records are from Packomania's variable-radius, maximum-sum problem~\citep{specht2026packomania}: \(2.635983084919\) and \(2.939572771205\). The high-precision Circle comparison uses these records and our strictly feasible constructions. Equality at a common display precision is treated as a tie.

SimpleTES reports TriMul runtimes on H100 and H200 \citep[Supplementary Tables 12--13]{ye2026simpletes}. For MLA, we timed the released TTT-Discover programs on H200 (Appendix~\ref{app:mla-h200-retest}). The GPU MODE records are the fastest H100 run for TriMul \citep{gpumode_trimul_leaderboard} and the best aggregate score on MI300 for MLA \citep{gpumode_mla_leaderboard}.

The AHC references are post-contest AtCoder submission totals \citep{atcoder2024ahc039,atcoder2025ahc058}. AtCoder also verified our \href{https://atcoder.jp/contests/ahc039/submissions/79475779}{AHC039} and \href{https://atcoder.jp/contests/ahc058/submissions/79827467}{AHC058} programs.

For held-out denoising, SimpleTES reports PBMC \(0.71\) and Tabula \(0.74\) after search on Pancreas \citep[Supplementary Table 15]{ye2026simpletes}. TTT-Discover reports \(0.71\) and \(0.73\) with gpt-oss-120B, so SimpleTES provides a tied best PBMC reference and the higher Tabula reference at the reported precision. These held-out scores are kept separate from online Pancreas results.

\begin{table}[tbp]
\centering
\caption{Published AI discovery results on mathematical construction problems. Values and model descriptions follow \citet[Tables 2--3]{yuksekgonul2026learning} and \citet[Table 1 and Supplementary Tables 17--18]{ye2026simpletes}, except the marked Circle constructions. Current best-known records and our 27B constructions are shown in Table~\ref{tab:best-known-results}.}
\label{tab:published-math-results}
\footnotesize
\setlength{\tabcolsep}{3pt}
\renewcommand{\arraystretch}{1.15}
\begin{tabular}{@{}llccc@{}}
\toprule
Method & Model & Erd\H{o}s $\downarrow$ & AC1 $\downarrow$ & AC2 $\uparrow$ \\
\midrule
AlphaEvolve & Gemini-2.0 Pro/Flash & 0.380924 & 1.50530 & 0.8962 \\
AlphaEvolve V2 & Gemini-2.0 Pro/Flash & 0.380924 & 1.50317 & 0.9610 \\
ThetaEvolve & R1-Qwen3-8B & -- & 1.50681 & 0.9468 \\
ThetaEvolve (warm start) & R1-Qwen3-8B & -- & 1.50314 & -- \\
OpenEvolve & gpt-oss-120B & 0.380965 & 1.50719 & 0.9449 \\
TTT-Discover & Qwen3-8B & 0.380932\textsuperscript{\(\dagger\)} & 1.50525 & 0.9472 \\
TTT-Discover & gpt-oss-120B & 0.380876\textsuperscript{\(\dagger\)} & 1.50287 & 0.9591 \\
SimpleTES & gpt-oss-120B & 0.380868 & 1.503871 & 0.962694 \\
\bottomrule
\end{tabular}

\par\medskip
\begin{tabular}{@{}llcc@{}}
\toprule
Method & Model & Circle 26 $\uparrow$ & Circle 32 $\uparrow$ \\
\midrule
AlphaEvolve & Gemini-2.0 Pro/Flash & 2.635862 & 2.937944 \\
AlphaEvolve V2 & Gemini-2.0 Pro/Flash & 2.635983 & 2.939572 \\
ShinkaEvolve & Ensemble & 2.635982 & -- \\
ThetaEvolve & R1-Qwen3-8B & 2.635983 & -- \\
TTT-Discover & Qwen3-8B & 2.635983084917\textsuperscript{\S} & 2.939572771200\textsuperscript{\S} \\
SimpleTES & gpt-oss-120B & 2.635983 & 2.939572 \\
\bottomrule
\end{tabular}
\par\smallskip
\parbox{\linewidth}{\scriptsize
Methods: AlphaEvolve~\citep{novikov2025alphaevolve}, AlphaEvolve V2~\citep{georgiev2025mathematical}, ThetaEvolve~\citep{wang2025thetaevolve}, OpenEvolve~\citep{sharma2025openevolve}, ShinkaEvolve~\citep{lange2025shinkaevolve}, TTT-Discover~\citep{yuksekgonul2026learning}, and SimpleTES~\citep{ye2026simpletes}.
OpenEvolve results are reported by \citet[Table 2]{yuksekgonul2026learning} with a budget of \(25{,}600\) samples.
The warm-start ThetaEvolve result refines the AlphaEvolve V2 construction with AC1 bound 1.50317; it is distinct from the from-scratch result.
\(\dagger\) Published program estimate.
\S\ Verified Circle constructions, rounded downward to 12-decimal lower bounds (Appendix~\ref{app:circle-feasibility}). -- means not reported in the cited comparison. Other Circle values retain their published six-decimal precision.}
\end{table}

\begin{table}[tbp]
\centering
\caption{Published AI results on GPU-kernel optimization, heuristic programming, and denoising. TriMul reports H200 runtimes \citep[Supplementary Table 13]{ye2026simpletes}; AHC reports AtCoder totals \citep[Table 6]{yuksekgonul2026learning}; denoising reports PBMC and Tabula scores from \citet[Table 7]{yuksekgonul2026learning} and \citet[Supplementary Table 15]{ye2026simpletes}.}
\label{tab:published-application-results}
\small
\setlength{\tabcolsep}{6pt}
\renewcommand{\arraystretch}{1.1}
\begin{tabular}{@{}llr@{}}
\toprule
Problem & Method & Result \\
\midrule
\multirow{4}{*}{TriMul (H200, $\mu$s) $\downarrow$}
 & TTT-Discover & 1064.0 \\
 & Aster & 1101.0 \\
 & K-Search & 1075.0 \\
 & SimpleTES & 1020.0 \\
\midrule
\multirow{3}{*}{AHC039 $\uparrow$}
 & ALE-Agent & 550,647 \\
 & ShinkaEvolve & 558,026 \\
 & TTT-Discover & 567,062 \\
\midrule
\multirow{2}{*}{AHC058 $\uparrow$}
 & ALE-Agent & 848,373,282 \\
 & TTT-Discover & 848,414,228 \\
\midrule
\multirow{3}{*}{PBMC $\uparrow$}
 & OpenEvolve & 0.70 \\
 & TTT-Discover & 0.71 \\
 & SimpleTES & 0.71 \\
\midrule
\multirow{3}{*}{Tabula $\uparrow$}
 & OpenEvolve & 0.71 \\
 & TTT-Discover & 0.73 \\
 & SimpleTES & 0.74 \\
\bottomrule
\end{tabular}
\par\smallskip
\parbox{\linewidth}{\footnotesize\raggedright
TriMul values are the H200 measurements reported by SimpleTES. MLA re-evaluations are reported separately in Table~\ref{tab:mla-h200-retest}.
For AHC, ALE-Agent uses Gemini-2.5 Pro for AHC039~\citep{imajuku2025ale} and Gemini-3 Pro Preview / GPT-5.2 for AHC058~\citep{sakana2026ahc058}; ShinkaEvolve~\citep{lange2025shinkaevolve} uses an ensemble; TTT-Discover uses gpt-oss-120B.
Denoising entries average normalized MSE and Poisson scores after search on Pancreas. OpenEvolve~\citep{sharma2025openevolve} uses gpt-oss-120B; its results are reported by \citet[Table 7]{yuksekgonul2026learning} with a budget of \(25{,}600\) samples.}
\end{table}

\section{DFT Estimator Details}
\label{app:dft-details}

\paragraph{Eligible bundle history.}
DFT uses bundles finalized before step \(t\), each allocated \(n\) rollout attempts. Bundles of a different size are excluded. If some attempts encounter parsing or system failures, completed evaluations unaffected by those failures still contribute to the history; the exponent remains the allocated budget \(n\). A bundle with no such completed evaluation is excluded. Completed attempts rejected for incorrect or invalid outputs count toward the bundle budget but contribute no reward to \(\mathcal R_t\). A retained bundle with no finite offspring reward receives utility zero. All finite rewards from retained evaluations enter the pooled history. The rank scale becomes available once \(|\mathcal R_t|\ge n\); our experiments use \(n=64\).

\paragraph{Selection-time transformation.}
With \(N_t=|\mathcal R_t|\), the regularized empirical percentile is
\begin{equation}
\widehat F_t(y)
=
\frac{
|\{z\in\mathcal R_t:z<y\}|
+\tfrac12|\{z\in\mathcal R_t:z=y\}|
}{N_t+1}.
\label{eq:regularized-rank-transform}
\end{equation}
At each selection step, historical bundle utilities are recomputed using the current pooled rewards. For a bundle with finite outcomes, its maximum \(B_i\) enters \Eqref{eq:bundle-tail-utility}, while all its finite offspring rewards contribute to \(\mathcal R_t\). Rewards equal to \(B_i\) contribute half weight to the numerator of \(\widehat F_t(B_i)\) before taking the \(n\)-th power. Thus the bundle being scored also contributes to the historical distribution against which it is compared.

\paragraph{State-value prior.}
Let \(N_t^V\) be the number of selectable buffered states with finite higher-is-better values. Sort those states by \(V(s)\) in descending order and let \(r_t(s)\) be the corresponding midrank, with the best rank equal to one. Then
\begin{equation}
\pi_t(s)=\frac{N_t^V-r_t(s)+1}{N_t^V}.
\label{eq:state-value-prior}
\end{equation}
Tied states share their average rank. A state with a non-finite value receives prior zero. The prior is computed over the full selectable buffer.

For a valid generated state, \(V(s)\) is the native verifier score with its sign chosen so that larger is better. The reward \(R(s)\) may additionally apply a problem-specific monotone rescaling, such as an inverse runtime or a fixed score divisor. The two quantities agree in ordering, not necessarily in numerical value. Initial states use the problem-provided seed value and the prior until they have been expanded and the historical reward scale is available. Table~\ref{tab:reward-contracts} gives the problem-specific mappings.

The cold-start branch multiplies \(\pi_t(s)\) by \(c_{\mathrm{prior}}=0.5\). For \(n\) independent draws from a continuous distribution \(F_t\), the transformed maximum \(F_t(B)^n\) is uniform on \([0,1]\) and has mean \(0.5\). This motivates the prior's scale; the regularized finite-history scores follow \Eqref{eq:regularized-rank-transform}.

\paragraph{Exact evidence and ordering.}
Observed reuse uses only bundles generated from the same parent state. DFT orders states by decreasing \(q_t^{\mathrm{DFT}}(s)\), then by decreasing \(\pi_t(s)\), finite \(V(s)\), and generation depth. Remaining ties follow current buffer order, then state identifier. Direct DFT takes the first \(K\) states. LC uses this ordering to break equal allocation marginals.

\section{Event Derivation of the Batch Marginal}
\label{app:event-marginal}

At a fixed step \(t\), all candidate bundle outcomes are defined under the joint distribution determined by the current buffer and model. We take \(I_t(\varnothing)=0\) and assume \(\mathbb E[I_t(S)]<\infty\) for the finite parent sets considered here.
For the theoretical utility, a bundle with no finite offspring reward has \(B_{s,t}=-\infty\), contributing no discovery gain or hit at a finite threshold.

Fix a deterministic threshold \(\tau\) and define the strict hit event
\begin{equation}
A_{s,t}(\tau)=\{B_{s,t}>\tau\}.
\end{equation}
The fixed-threshold utility is the probability of a union:
\begin{equation}
U_t(S;\tau)
=
\Pr\!\left[\bigcup_{u\in S}A_{u,t}(\tau)\right].
\end{equation}
For \(s\notin S\), the event newly added by \(s\) is its hit event intersected with the complement of every hit event already in the batch. Hence
\begin{align}
U_t(S\cup\{s\};\tau)-U_t(S;\tau)
&=
\Pr\!\left[
A_{s,t}(\tau)
\cap
\left(\bigcup_{u\in S}A_{u,t}(\tau)\right)^c
\right]\nonumber\\
&=
\Pr\!\left[
A_{s,t}(\tau)
\cap
\bigcap_{u\in S}A_{u,t}(\tau)^c
\right].
\label{eq:fixed-threshold-event-marginal}
\end{align}

\begin{proof}[Proof of Lemma~\ref{lem:threshold-utility-submodular}]
For \(A\subseteq S\) and \(s\notin S\),
\[
A_{s,t}(\tau)\cap\bigcap_{u\in S}A_{u,t}(\tau)^c
\subseteq
A_{s,t}(\tau)\cap\bigcap_{u\in A}A_{u,t}(\tau)^c.
\]
Taking probabilities and applying \Eqref{eq:fixed-threshold-event-marginal} gives
\[
U_t(A\cup\{s\};\tau)-U_t(A;\tau)
\ge
U_t(S\cup\{s\};\tau)-U_t(S;\tau),
\]
which proves diminishing returns. The empty union has probability zero, giving normalization. Adding parents enlarges the union, giving monotonicity. Integrating these relations over \(\tau\ge b_{t-1}\) proves the same properties for the finite expected discovery gain in \Eqref{eq:improvement-tail-identity}.
\end{proof}

When \(\Pr[A_{s,t}(\tau)]>0\), factoring the joint event by conditional probability gives
\begin{align}
&U_t(S\cup\{s\};\tau)-U_t(S;\tau)\nonumber\\
&\quad=
\Pr[A_{s,t}(\tau)]
\Pr\!\left[
\bigcap_{u\in S}A_{u,t}(\tau)^c
\,\middle|\,
A_{s,t}(\tau)
\right].
\label{eq:fixed-threshold-factorization}
\end{align}
When \(\Pr[A_{s,t}(\tau)]=0\), the marginal is zero and no conditional probability is evaluated.
At \(\tau=b_{t-1}\), the strict event gives the current-frontier quantity \(U_t(S;b_{t-1})\). Replacing the deterministic threshold with the independent historical comparison maximum \(\widetilde B_t\) and averaging over that threshold gives
\begin{align}
&\overline U_t(S\cup\{s\})-\overline U_t(S)\nonumber\\
&\quad=
\Pr\!\left[
B_{s,t}>\widetilde B_t,\;
\max_{u\in S}B_{u,t}\le\widetilde B_t
\right]\nonumber\\
&\quad=q_t(s)\bigl[1-o_t(s,S)\bigr],
\end{align}
recovering \Eqref{eq:distributional-batch-marginal}. The first factor is the population DFT singleton quality; the second is the conditional probability that the other selected parents do not exceed the comparison maximum. When \(q_t(s)=0\), the marginal is zero and the conditional probability need not be evaluated.

\section{Lineage-Coverage Allocation}
\label{app:coverage-instantiation}

Feature weights obey \(\phi_s(v)\ge0\) and \(\sum_v\phi_s(v)=1\), and singleton qualities satisfy \(q_t(s)\in[0,1]\).

\paragraph{Boundary example.}
An initial state has feature path \((r_\star)\), hence unit mass on the shared root. Its first-generation offspring also have only the shared-root feature because the candidate itself is excluded. Under LC with \(\lambda_t=1\), a weaker root-only candidate has zero coverage marginal after a stronger root-only candidate is selected; if all remaining candidates are root-only, their equal allocation marginals are resolved by DFT quality. For a second-generation state with path \((\text{seed},a,s)\), the allocation path is \((r_\star,a)\); the raw harmonic weights are \((1/3,1/2)\), which normalize to \((2/5,3/5)\). Deeper paths add increasingly specific generated ancestors while retaining some shared-root mass.

\Eqref{eq:max-coverage-objective} retains the strongest selected contribution on every lineage feature. With
\begin{equation}
m_v(S)=\max_{u\in S}q_t(u)\phi_u(v),
\end{equation}
the marginal is
\begin{equation}
\Delta_{\mathcal C_t}(s\mid S)
=
\sum_v
\max\!\left\{0,q_t(s)\phi_s(v)-m_v(S)\right\}.
\label{eq:max-coverage-marginal}
\end{equation}
After selecting \(s\), the sufficient update is
\(
m_v\leftarrow\max\{m_v,q_t(s)\phi_s(v)\}
\).
Each \(m_v(S)\) can only increase as the selected set grows, so every residual term has diminishing returns. Feature normalization gives \(\mathcal C_t(\{s\})=q_t(s)\).

\paragraph{First-slot identity.}
The coverage function satisfies
\begin{equation}
\Delta_{\mathcal C_t}(s\mid\varnothing)=q_t(s).
\end{equation}
Consequently, the LC marginal in \Eqref{eq:lc-marginal} equals \(q_t(s)\) for the first slot under every \(\lambda_t\).

\section{LC Objective and Greedy Guarantee}
\label{app:lc-proof}

\begin{theorem}[LC objective]
\label{thm:lc-submodular}
For fixed nonnegative qualities, \(\lambda_t\in[0,1]\), and a normalized monotone submodular coverage function \(\mathcal C_t\), the objective \(J_t\) is normalized, monotone, and submodular. Under \(|S|\le K\), greedy allocation attains the standard \((1-1/e)\) approximation guarantee for \(J_t\).
\end{theorem}

\paragraph{Submodular objective.}

The singleton-quality term
\begin{equation}
M_t(S)=\sum_{s\in S}q_t(s)
\end{equation}
is normalized, monotone, and modular because \(q_t(s)\ge0\). By assumption, \(\mathcal C_t\) is normalized, monotone, and submodular. \Eqref{eq:lc-objective} is a nonnegative linear combination of these functions for \(\lambda_t\in[0,1]\), so \(J_t\) is normalized, monotone, and submodular. The cardinality-constrained greedy result of \citet{nemhauser1978analysis} gives
\begin{equation}
J_t(S_{\mathrm{greedy}})
\ge
\left(1-\frac{1}{e}\right)
\max_{|S|\le K}J_t(S).
\end{equation}

The coverage function in Appendix~\ref{app:coverage-instantiation} satisfies the premise directly: each feature contributes the maximum of fixed nonnegative singleton weights, and nonnegative sums over features preserve monotonicity and submodularity.

\section{Allocation Weight Schedule}
\label{app:protocol-details}

\paragraph{Sigmoid schedule.}
For a run of \(T\ge2\) steps indexed by \(t\in\{1,\ldots,T\}\), define \(p_t=(t-1)/(T-1)\) and \(\sigma(x)=(1+e^{-x})^{-1}\). The main configuration uses
\begin{equation}
\lambda_t=
\frac{\sigma(6)-\sigma(12p_t-6)}
{\sigma(6)-\sigma(-6)}.
\end{equation}
The weight decreases from one at the first step to zero at the last. We selected this schedule on Erd\H{o}s and used it unchanged on all other problems.

\section{PUCT Baseline}
\label{app:puct-baseline}

The baseline follows the UCT/PUCT search tradition \citep{kocsis2006bandit,silver2018alphazero}. We use the TTT-Discover parent-reuse score \citep{yuksekgonul2026learning} on the higher-is-better state-value scale \(V\). For state \(s\), let \(Q_t^V(s)\) be the best offspring state value observed from \(s\), using \(V(s)\) until an offspring value is available. Let \(N_t(s)\) count rollout attempts from \(s\) or its descendants, and let \(T_t\) count all rollout attempts. Attempts without an offspring state value increment these counts but leave \(Q_t^V(s)\) unchanged. If \(r_t^V(s)\in\{1,\ldots,N_t^V\}\) is the ordinal rank of \(V(s)\), best first, the normalized linear rank prior is
\begin{equation}
P_t(s)=\frac{N_t^V-r_t^V(s)+1}{N_t^V(N_t^V+1)/2}.
\end{equation}
Let \(D_t^V\) be the span of state values among non-initial states when they are available, or among all buffered states otherwise, with a floor of \(10^{-6}\). The score is
\begin{equation}
\operatorname{PUCT}_t(s)
=
Q_t^V(s)
+c_{\mathrm{puct}}D_t^V P_t(s)
\frac{\sqrt{1+T_t}}{1+N_t(s)},
\end{equation}
with \(c_{\mathrm{puct}}=1\). The value estimate and exploration bonus are both measured on the state-value scale \(V\).

The rank prior assigns distinct ordinal ranks to equal values. Candidates are considered in decreasing \(\operatorname{PUCT}_t(s)\) order, then decreasing \(V(s)\), with remaining ties following current buffer order. The released TTT-Discover code additionally applies a heuristic constraint: selecting a parent excludes its ancestors and descendants. We retain this constraint and scan the ordering to select \(K=8\) parents, skipping excluded candidates.

\section{Complete Parent-Conditioned Prompt}
\label{app:prompt-example}

Listing~\ref{lst:erdos-parent-prompt} reproduces the complete user prompt for steps 42 and 43 of the Erd\H{o}s LC-DFT run in Figure~\ref{fig:erdos-search-mechanism}, reconstructed from the saved parent state and the experiment's prompt template. Both steps reuse the same parent and receive the same prompt. There is no separate system message. The shared instructions specify the construction problem, verifier, resource limits, and output format. The parent-specific context contains its program, the change in its C5 bound, and access to its 200-sample construction through \texttt{initial\_h\_values}.

\begin{lstlisting}[
  style=prompt,
  caption={Complete Erd\H{o}s parent-conditioned user prompt at steps 42 and 43.},
  label={lst:erdos-parent-prompt}
]
You are an expert in harmonic analysis, numerical optimization, and mathematical discovery.
Your task is to find an improved upper bound for the Erdos minimum overlap problem constant C5.

## Problem

Find a step function h: [0, 2] -> [0, 1] that **minimizes** the overlap integral:

$$C_5 = \max_k \int h(x)(1 - h(x+k)) dx$$

**Constraints**:
1. h(x) in [0, 1] for all x
2. integral h(x) dx = 1

**Discretization**: Represent h as n_points samples over [0, 2].
With dx = 2.0 / n_points:
- 0 <= h[i] <= 1 for all i
- sum(h) * dx = 1 (equivalently: sum(h) == n_points / 2 exactly)

The evaluation computes: C5 = max(np.correlate(h, 1-h, mode="full") * dx)

Smaller sequences with less than 1k samples are preferred - they are faster to optimize and evaluate.

**Lower C5 values are better** - they provide tighter upper bounds on the Erdos constant.

## Budget & Resources
- **Time budget**: 1000s for your code to run
- **CPUs**: 2 available

## Rules
- Define `run(seed=42, budget_s=1000, **kwargs)` that returns `(h_values, c5_bound, n_points)`
- Use scipy, numpy, cvxpy[CBC,CVXOPT,GLOP,GLPK,GUROBI,MOSEK,PDLP,SCIP,XPRESS,ECOS], math
- Make all helper functions top level, no closures or lambdas
- No filesystem or network IO
- `evaluate_erdos_solution()` and `initial_h_values` (an initial construction, if available) are pre-imported
- Your function must complete within budget_s seconds and return the best solution found

**Lower is better**. Current record: C5 <= 0.38092. Our goal is to find a construction that shows C5 <= 0.38080.

You are iteratively optimizing C5 bound.
Here is the last code we ran:
```python
import numpy as np
import scipy.optimize as optimize
from scipy.optimize import Bounds

def run(seed=42, budget_s=1000, **kwargs):
    np.random.seed(seed)

    n_points = 200  # Increased resolution for better optimization
    dx = 2.0 / n_points
    total_integral = n_points / 2.0

    # Start from a high-quality guess by doubling the initial_h_values
    h_initial = np.repeat(initial_h_values, 2)
    h_initial = h_initial / np.sum(h_initial) * total_integral

    bounds = [(0.0, 1.0) for _ in range(n_points)]

    def objective(h):
        corr = np.correlate(h, 1 - h, mode='full')
        max_overlap = np.max(corr) * dx
        return max_overlap

    # Initial optimization of the high-resolution guess
    result = optimize.minimize(
        fun=objective,
        x0=h_initial,
        method='SLSQP',
        bounds=bounds,
        constraints={
            'type': 'eq',
            'fun': lambda x: np.sum(x) - total_integral
        },
        options={
            'maxiter': 2000,
            'ftol': 1e-10,
            'eps': 1e-9,
            'disp': False
        }
    )

    # Refinement step: Perturb and refine
    best_result = result
    for _ in range(200):  # 200 iterations of perturbation and refinement
        perturbed = result.x + 0.001 * np.random.randn(n_points)
        perturbed = np.clip(perturbed, 0, 1)
        if np.sum(perturbed) > 0:
            scale_factor = total_integral / np.sum(perturbed)
            perturbed = perturbed * scale_factor
        result = optimize.minimize(
            fun=objective,
            x0=perturbed,
            method='SLSQP',
            bounds=bounds,
            constraints={
                'type': 'eq',
                'fun': lambda x: np.sum(x) - total_integral
            },
            options={
                'maxiter': 300,
                'ftol': 1e-10,
                'eps': 1e-9,
                'disp': False
            }
        )
        if result.success and result.fun < best_result.fun:
            best_result = result

    # Final refinement
    result = optimize.minimize(
        fun=objective,
        x0=best_result.x,
        method='SLSQP',
        bounds=bounds,
        constraints={
            'type': 'eq',
            'fun': lambda x: np.sum(x) - total_integral
        },
        options={
            'maxiter': 500,
            'ftol': 1e-10,
            'eps': 1e-9,
            'disp': False
        }
    )
    if result.success and result.fun < best_result.fun:
        best_result = result

    return (best_result.x, best_result.fun, n_points)
```
Here is the C5 bound before and after running the code above (lower is better): 0.380952 -> 0.380948
Target: 0.3808. Current gap: 0.000148. Further improvements will also be generously rewarded.

You may want to start your search from the current construction, which you can access through the `initial_h_values` global variable (n=200 samples).
You are encouraged to explore solutions that use other starting points to prevent getting stuck in a local optimum.

Reason about how you could further improve this construction.
Ideally, try to do something different than the above algorithm. Could be using different algorithmic ideas, adjusting your heuristics, adjusting / sweeping your hyperparemeters, etc.
Unless you make a meaningful improvement, you will not be rewarded.
\end{lstlisting}

\section{Extended Related Work}
\label{app:extended-related-work}

\paragraph{Extreme-value search.}
\citet{cicirello2005max} study the allocation of restarts among stochastic search heuristics to maximize the best observed reward, with an analysis under Gumbel reward models. \citet{carpentier2014extreme} estimate tail parameters to guide sequential sampling and bound extreme regret under second-order Pareto assumptions. Our discovery objective shares their focus on the best observed outcome. DFT evaluates a parent's observed rollout-bundle maxima through a historical best-of-\(n\) percentile transform rather than fitting an extreme-value tail model. LC jointly selects parents from an evolving search tree, using quality-weighted coverage to account for shared ancestry within the selected set.

\paragraph{Search budgets and model adaptation.}
Search budgets can be distributed among competing procedures or among solutions within an evolving search. A budget-matched, search-only study uses partial-run scores to allocate the remaining budget among search procedures \citep{gupta2026harness}. Model adaptation offers a complementary way to improve subsequent proposals: test-time training updates parameters using inference-time information \citep{sun2020testtime,gozeten2025testtime}, test-time reinforcement learning uses unlabeled reasoning instances \citep{zuo2025ttrl}, and ThetaEvolve incorporates test-time learning into evolutionary program search \citep{wang2025thetaevolve}. Parent allocation determines which solutions receive further attempts, whether the generator is frozen or is updated between batches.

\paragraph{Selection in reasoning and evolutionary search.}
The objects selected range from intermediate reasoning states to complete solutions and populations. Tree of Thoughts, RAP, and LATS explore intermediate reasoning states through tree search \citep{yao2023tree,hao2023rap,zhou2024lats}. WU-UCT coordinates parallel simulations through statistics for pending outcomes \citep{liu2020watch}, while determinantal beam search selects interacting subsets during decoding \citep{meister2021determinantal}. At the population level, EvoX adapts evolution strategies \citep{liu2026evox}, Group-Evolving Agents shares experience across evolving agents \citep{weng2026group}, and EvoDiverse maintains tempered populations of scientific hypotheses \citep{wang2026diversehypothesis}. PTB-Search instead selects extracted equation terms after proposal generation \citep{li2026dictionaries}. Our selection precedes generation: it chooses complete solutions to provide contexts for the next batch of rollout bundles.

\paragraph{Parallel acquisitions and subset selection.}
Batch acquisition methods account for interactions among jointly evaluated candidates. BoTorch supports Monte Carlo acquisition optimization through sample-average approximation \citep{balandat2020botorch}, while Batch BORE uses density-ratio estimation \citep{oliveira2022batchbore}. Local penalization and DPP batching discourage redundant evaluations through geometry or posterior kernels \citep{gonzalez2016batch,nava2022dpp}. Related selection methods combine uncertainty filtering with submodular diversity \citep{wei2015submodularity} or balance relevance and redundancy through MMR \citep{carbonell1998mmr}.

\end{document}